\documentclass{article}

\usepackage{arxiv}

\usepackage{fontspec}
\usepackage{graphicx}
\graphicspath{ {./figures/} }
\usepackage{url}
\usepackage{natbib}
\usepackage{amsmath}
\usepackage{hyperref}
\usepackage{cleveref}
\usepackage{booktabs}
\usepackage[title]{appendix}
\usepackage[table]{xcolor}
\usepackage{float}
\usepackage{mdframed}
\usepackage{tabularx}
\usepackage{array}
\usepackage{ragged2e}
\usepackage{amsfonts}
\usepackage{makecell,multirow}
\usepackage{caption}
\colorlet{blue}{black}

\usepackage{polyglossia}
\setdefaultlanguage{english}
\setotherlanguage{arabic}

\newfontfamily\arabicfont{DejaVuSans}[Script=Arabic, Path=./fonts/, Extension=.ttf, UprightFont=*, BoldFont=*-Bold, ItalicFont=*, BoldItalicFont=*-Bold]

\title{Towards Lexical-Diversity-Centric Language Resources}

\author{
    Hadi Khalilia \\
    Department of Information Engineering and Computer Science \\
    University of Trento, Trento, Italy \\
    Palestine Technical University--Kadoorie, Palestine \\
    \texttt{hadi.khalilia@unitn.it}, \texttt{h.khalilia@ptuk.edu.ps} \\
}

\date{}

\renewcommand{\headeright}{}
\renewcommand{\undertitle}{}
\renewcommand{\shorttitle}{Towards Lexical-Diversity-Centric Language Resources}

\hypersetup{
pdftitle={Towards Lexical-Diversity-Centric Language Resources},
pdfauthor={Hadi Khalilia},
pdfkeywords={Linguistic gap, language diversity, expert-sourcing, crowdsourcing, multilingual lexicon, lexical typology},
}

\begin{document}
\maketitle

\begin{abstract}
Lexical-semantic resources are fundamental to multilingual natural language processing (NLP), yet existing resources often inadequately represent linguistic diversity due to incomplete lexical coverage, English-centric construction practices, and the limited representation of language- and culture-specific concepts and cross-lingual lexical gaps. This paper introduces a lexical-diversity-centric approach to multilingual resource development that explicitly models both lexical equivalence and untranslatability. We propose a hybrid, human-centered framework that integrates expert-sourcing with a scalable crowdsourcing methodology to systematically identify lexical gaps and equivalent lexicalizations. The framework adopts a \textit{bidirectional} design that avoids reliance on English as a pivot language and is operationalized through LingoGap, a crowdsourcing platform developed specifically for this purpose. The approach is evaluated across linguistically diverse languages and dialects and multiple semantic domains, with a particular focus on kinship and basic-level categories. The experiments reveal substantial lexical variation not only across typologically distinct languages but also among closely related languages and dialects, demonstrating that linguistic relatedness does not necessarily imply lexical or conceptual equivalence. The resulting datasets contain thousands of explicitly identified lexical gaps and equivalent lexicalizations, while the crowdsourcing experiments consistently achieve high inter-annotator agreement. A complementary evaluation using DeepSeek-V3, Gemini 2.0 Flash, and GPT-4o shows that current large language models remain substantially less reliable than human annotators in identifying lexical gaps, frequently producing literal or semantically approximate translations rather than recognizing lexical untranslatability. Overall, the findings demonstrate that expert-sourcing and crowdsourcing provide complementary mechanisms for balancing semantic precision and scalability. By explicitly capturing cross-lingual lexical variation rather than assuming universal lexical equivalence, the proposed framework supports the development of more inclusive, culturally grounded, and semantically accurate multilingual lexical resources while providing valuable data for evaluating and improving multilingual NLP and AI systems.
\end{abstract}


\section{Introduction}

Lexical-semantic resources (LSRs), such as WordNets and lexicons, constitute a foundational component of modern natural language processing (NLP). They provide structured representations of word meanings and semantic relations, supporting numerous applications, including information retrieval, machine translation, and word sense disambiguation  \citep{katsuta2020lexical,campolungo2022dibimt,loureiro2019language,barbouch2021wn}. Despite the rapid progress of data-driven approaches and large language models (LLMs), LSRs remain essential for ensuring semantic interpretability, consistency, and cross-lingual alignment in AI systems.

However, existing LSRs exhibit significant limitations in representing the full spectrum of linguistic diversity. A central issue is the pervasive \textit{bias} toward English-centric representations, largely due to the widespread use of lexicons such as Princeton WordNet (PWN) \citep{miller1995} as a pivot for multilingual resource construction. This practice often results in incomplete or distorted representations of non-English languages, in which language- and culture-specific concepts are either omitted or forced into inadequate approximations \citep{khalilia2021a,khalilia2021b}. Consequently, many LSRS fail to capture lexical diversity, defined as variation in how languages conceptualize and lexicalize meaning.

One of the most critical manifestations of lexical diversity is the presence of cross-lingual lexical gaps, i.e., ``\textit{cases where a concept expressed in one language has no direct equivalent in another}''. Such gaps arise from differences in cultural practices, social structures, and cognitive categorization. For example, kinship systems and food-related terminology often reveal fine-grained distinctions in one language that are absent in another. For instance, ``the Arabic word \textarabic{خالة}, meaning \textit{the sister of one’s mother}, has no direct counterpart in English, just as the English term \textit{sibling} lacks an exact equivalent in Arabic or in languages such as Japanese and Italian'' \cite{khishigsuren2022}.
These gaps are not merely linguistic curiosities; they pose concrete challenges for NLP systems. As illustrated in prior work, even state-of-the-art machine translation systems can produce semantically incorrect outputs when confronted with such gaps due to the lack of appropriate lexical representations \citep{giunchiglia2023representing}. For instance, ``when translating the English sentence \textit{``his cousin gave birth to twins''}, Google Translate produces the Arabic output ``\textarabic{أنجب ابن عمه توأما}'' (``a’njaba ibna a’mihi tawaman''), meaning \textit{``his father’s brother’s son gave birth to a twin''}. Although syntactically correct, this translation introduces the unintended meaning of a male giving birth, highlighting a lexical gap—specifically, the absence of an equivalent Arabic term for \textit{cousin}''.

The implications of lexical diversity extend beyond machine translation. In multilingual NLP, lexical gaps complicate the alignment of semantic representations across languages and limit the ability of computational models to preserve language-specific conceptual distinctions \citep{giunchiglia2023representing}. 
Similar challenges arise for LLMs, which may fail to distinguish genuine lexical equivalence from approximate or literal translations, particularly for culturally grounded concepts and low-resource languages \textcolor{blue}{ \citep{robinson2023chatgpt}}. Explicitly representing lexical gaps, equivalent lexical items, and language-specific concepts in diversity-aware lexical resources can therefore improve semantic fidelity, enrich multilingual LSRs, and provide valuable resources for evaluating and adapting multilingual AI systems. This is particularly important for underrepresented languages, where limited lexical and textual coverage may otherwise reinforce existing representational inequalities.


Despite the importance of lexical diversity, current approaches to constructing multilingual LSRs lack systematic and scalable mechanisms for identifying and explicitly representing lexical gaps. Existing methodologies are often \textit{unidirectional}, rely on English as a \textit{pivot language}, and cover a limited range of languages or semantic domains \citep{bella2024tackling}. Expert-driven approaches provide high-quality linguistic judgments but are difficult to scale, whereas automated approaches may overlook subtle semantic and cultural nuances. Crowdsourcing offers greater scalability and access to native-speaker knowledge, but requires rigorous mechanisms for ensuring annotation quality. Moreover, the increasing capabilities of LLMs raise an important additional question: whether such models can reliably perform lexical-diversity annotation or whether human linguistic knowledge remains necessary for identifying genuine lexical gaps. These limitations motivate the need for a systematic framework that combines semantic precision, scalability, cross-linguistic coverage, and explicit modeling of lexical untranslatability.

\textcolor{blue}{To address these challenges, this article adopts a \textit{lexical-diversity-centric} perspective on language resource development. The central principle is to prioritize lexical diversity over presumed cross-lingual equivalence as the organizing principle for constructing multilingual LSRs. Rather than assuming that meanings can always be directly aligned across languages, the proposed approach explicitly models both lexical equivalences and lexical gaps, thereby capturing where languages overlap as well as where they diverge. To operationalize this perspective, we propose a hybrid, human-centered framework that integrates expert-sourcing with a scalable crowdsourcing methodology. The framework adopts a concept-centered approach grounded in the \textit{language-independent semantic} architecture of the Universal Knowledge Core (UKC), enabling cross-linguistic lexical comparisons without relying on English as an \textit{intermediary language}. Unlike traditional WordNet-based resources, the UKC organizes semantic relations among \textit{language-independent concepts} rather than language-specific synsets \citep{giunchiglia2018one}. Furthermore, \textit{bidirectional} annotation in the bilingual experiments facilitates the identification of asymmetric lexical gaps, while native-speaker contributions and expert validation support the identification of language-specific lexicalizations and previously unrepresented concepts.}


Against this background, this study seeks to address the following research questions:

\begin{itemize}
    \item[\textbf{RQ1.}] \textit{To what extent does lexical diversity occur across languages with different degrees of linguistic relatedness and across different semantic domains?}

    \item[\textbf{RQ2.}] \textit{How effectively can a hybrid framework combining expert-sourcing and crowdsourcing systematically identify and validate lexical gaps and culture-specific concepts across diverse low-resource settings?}

    \item[\textbf{RQ3.}] \textit{How do expert-sourcing and crowdsourcing complement each other in terms of semantic precision, scalability, and their suitability for constructing diversity-aware multilingual LSRs?}
    
\end{itemize}

\textcolor{blue}{The present study builds upon our previous research on expert-sourcing and crowdsourcing approaches to lexical diversity by integrating these complementary methodologies into a \textit{unified hybrid framework} for constructing diversity-aware LSRs. While \citet{Khalilia2025crowdsourcing} primarily investigated \textit{bidirectional} English--Arabic and Indonesian--Banjarese crowdsourcing experiments in the food domain, the present study substantially broadens the empirical scope by introducing additional \textit{bilingual} kinship experiments involving English--Persian, Arabic--Persian, and English--Turkish, as well as \textit{monolingual} experiments mapping language-independent kinship concepts to Turkish, Persian, and Maba. Furthermore, whereas the expert-sourcing approach presented by \citet{Khalilia2023} focused on the kinship domain, which exhibits \textit{substantial} linguistic and cultural diversity, the present study extends this approach to basic-level concepts, which are generally expected to exhibit relatively \textit{limited} lexical diversity. Specifically, approximately 1,000 basic-level concepts were investigated across \textit{eight} languages: Arabic, Persian, Turkish, Indonesian, Javanese, Banjarese, Urdu, and Punjabi. These additional experiments involved \textit{newly recruited participants} and generated new language-specific datasets, providing further empirical evidence of cross-linguistic lexical variation. Collectively, these extensions distinguish the present study from previous research by \textit{integrating} expert-sourcing and crowdsourcing into a \textit{unified methodological framework} and expanding its empirical validation across additional languages, semantic domains, experimental settings, and participant groups. Thus, the study contributes to the development of a more systematic and comprehensive methodology for constructing diversity-aware LSRs.}


\textcolor{blue}{The main contributions of this study are as follows:}

\begin{enumerate}
\item \textcolor{blue}{We introduce a \textit{hybrid methodology} that integrates \textit{expert knowledge} and \textit{crowdsourced contributions}, combining the strengths of both approaches to balance data quality and scalability in the construction of diversity-aware LSRs.}

\item \textcolor{blue}{We empirically evaluate the proposed methodology through \textit{multilingual experiments} across multiple semantic domains, including \textit{basic-level categories} and \textit{kinship}, demonstrating its effectiveness in identifying lexical gaps and capturing language- and culture-specific lexical diversity. Additionally, we investigate the capabilities and limitations of LLMs as automated annotators for identifying lexical equivalents and lexical gaps.}
\end{enumerate}

By shifting the focus from lexical equivalence to lexical diversity, this study contributes to the development of more inclusive, linguistically accurate, and culturally grounded language resources, with potential applications in multilingual AI systems.


The remainder of this paper is organized as follows. \Cref{secBackgroundRelatedWork} provides background and reviews related work on LSRs, linguistic diversity, lexical gaps, and LSR construction approaches. \Cref{secMethod} introduces the proposed hybrid framework, describing its expert-sourcing and crowdsourcing components. \Cref{secExperimentalSetup} describes the experimental setup, including the investigated languages and semantic domains, data collection procedures, evaluation criteria, participant recruitment and characteristics, and the evaluation of LLMs as annotators. \Cref{secResults} presents the experimental results across the investigated languages and semantic domains. \Cref{secDiscussion} discusses the key findings, their implications, and the strengths and limitations of the proposed framework. Finally, \Cref{secConclusion} summarizes the main contributions and outlines directions for future research.



\section{Background and Related Work}
\label{secBackgroundRelatedWork}

\subsection{Lexical-Semantic Resources}
\label{subsecLSRs}

LSRs are structured lexical databases that encode relationships between words and their meanings through lexical and semantic connections. They play a central role in NLP and computational linguistics by enabling systems to operate at the level of meaning rather than surface forms, thereby supporting semantically driven tasks. By organizing lexical units into interconnected structures, LSRs provide a computationally tractable representation of semantic knowledge.

LSRs are commonly categorized as either monolingual or multilingual. \textit{Monolingual} LSRs, such as Princeton WordNet (PWN) for English~\citep{miller1995}, describe the semantic organization of a single language, typically by grouping words into synsets that represent distinct senses. Each synset is associated with a definition and example usages and is linked to other synsets through semantic connections such as hypernymy and hyponymy. This structure facilitates the modeling of conceptual hierarchies and supports inference over lexical meaning. \textit{Multilingual} LSRs extend these representations across languages by linking lexical units through shared or aligned conceptual structures. Such resources are essential for cross-lingual tasks, including multilingual information retrieval and machine translation. However, establishing \textit{lexical equivalence} across languages is inherently complex, as semantic distinctions do not necessarily align across linguistic systems. Cross-lingual mappings may involve direct equivalence, partial overlap, or no correspondence, reflecting differences in conceptualization and lexicalization among languages. Many multilingual resources rely on pivot-based architectures, often using English as an \textit{intermediary}, such as Open Multilingual Wordnet (OMW)~\citep{bond2013}. While this strategy facilitates alignment, it can introduce systematic \textit{biases} that may omit \textit{language-specific concepts}.


The quality of LSRs is typically assessed in terms of semantic accuracy and lexical coverage \textcolor{blue}{\citep{navigli2012babelnet}}. Accuracy concerns the correctness of lexical entries, definitions, and semantic relations, whereas completeness refers to the extent to which a resource covers the relevant lexical items, word senses, and concepts \textcolor{blue}{\citep{navigli2010babelnet}}. In practice, LSRs often exhibit issues such as missing senses, incorrect or inconsistent mappings, and incomplete relational structures. These limitations can propagate to downstream applications, thereby affecting overall system performance. The problem is amplified in multilingual settings, where inconsistencies in cross-lingual alignment may lead to semantic distortions.

Coverage imbalance across languages poses an additional challenge: \textit{high-resource languages} are well represented, while \textit{low-resource languages} often lack comprehensive LSRs. This disparity limits the applicability of NLP systems in multilingual contexts and leads to uneven performance. Moreover, most existing LSRs do not explicitly represent \textit{lexical gaps}—cases where a concept in one language lacks a direct equivalent in another—reducing the ability of NLP systems to handle \textit{untranslatable} or \textit{culturally} specific concepts. These challenges highlight the need for approaches that explicitly account for linguistic diversity in LSR construction. In particular, representing cross-lingual variation—including lexical gaps and non-aligned conceptualizations—is essential to improve the coverage and reliability of multilingual LSRs.

\subsection{Linguistic Diversity and Lexical Gaps}
\label{subsecDiversityAndGaps}

Linguistic diversity reflects the wide variation in how languages encode and structure meaning, shaped by cultural, cognitive, and environmental factors. This diversity is particularly evident at the lexical level, where languages differ in how they partition semantic space and lexicalize concepts. For example, the word \textit{malga}, in the Italian Alps, refers to ``\textit{a traditional mountain restaurant}''. This term is rooted in Italian culture and lacks a direct equivalent outside the Alpine region \citep{helm2024}.
A central manifestation of linguistic diversity is untranslatability, often operationalized as cross-lingual lexical gaps. Such gaps arise for several reasons, including cultural specificity, differences in semantic granularity, and alternative conceptual categorizations. Kinship systems, for instance, provide well-documented examples of this variation: some languages encode distinctions such as maternal versus paternal relations or relative age, while others employ more general terms \citep{khishigsuren2022}. These patterns are systematically examined within lexical typology, which investigates how languages organize and encode meaning across semantic domains. Lexical typology shows that languages may share conceptual domains yet differ significantly in how these domains are lexicalized, and that certain concepts may be entirely absent from the lexicon of another language. Variation is also evident across dialects. For example, ``the Algerian Arabic term \textarabic{مَعزوزي} \textit{maazoozi}, meaning ``\textit{younger brother}'', has no equivalent in Gulf Arabic. Conversely, the Gulf Arabic term ``\textarabic{ابن العُود} \textit{ibn alood}'', meaning ``\textit{elder brother}'', is not used in most other Arabic dialects, including Algerian and Palestinian Arabic. Algerian Arabic, for instance, instead uses the term \textarabic{سِيدي} \textit{siedi}'' \citep{Khalilia2023}.

As noted above, these gaps have important implications for NLP systems. In machine translation, the absence of direct equivalents may produce overly general or semantically inaccurate outputs. Likewise, semantic representation models may struggle to encode culturally or \textit{language-specific concepts}, reducing expressiveness and introducing bias in downstream applications. For example, translating the English sentence \textit{This rice is tasty} into Swahili using Google Translate yields \textit{Mchele huu ni kitamu}, meaning ``\textit{This raw rice is tasty}''. Although syntactically correct, the translation reflects a lexical gap: Swahili distinguishes between \textit{mchele} (uncooked rice) and \textit{wali} (cooked rice), with no single term equivalent to English \textit{rice}. Such cases of \emph{linguistic bias} in language technologies—where technologies systematically favor certain languages—may be difficult to detect in monolingual settings but become evident in multilingual contexts \citep{bella2023,bella2022}.

The treatment of lexical gaps also presents challenges for evaluation methodologies. Standard metrics typically assume the availability of correct reference translations, an assumption that does not hold when multiple approximations are acceptable or no direct equivalent exists. This limitation underscores the need for evaluation frameworks that account for semantic variation and allow for controlled divergence in translation.

More broadly, linguistic diversity highlights fundamental limitations in NLP approaches that assume consistent semantic structures across languages. Addressing these limitations requires methods that explicitly identify and represent lexical gaps, as well as resources that capture cross-linguistic variability. Incorporating insights from lexical typology and cross-linguistic analysis is therefore essential for developing more accurate and inclusive models of meaning representation in multilingual settings.

\subsection{Approaches to LSR Construction}
\label{subsecRelatedWork}

The development of lexical-semantic resources has traditionally been approached through a combination of expert-driven methodologies, crowdsourcing techniques, and, more recently, automated or hybrid approaches. These paradigms differ in terms of scalability, quality control, and their ability to capture linguistic diversity, particularly in multilingual and low-resource settings.

\textit{Expert-driven} approaches rely on linguists or domain specialists to construct and validate LSRs through manual analysis. These methods typically ensure high levels of accuracy and conceptual clarity, as experts can account for subtle semantic distinctions and resolve ambiguities that are difficult to handle automatically. Such approaches have been widely used in the construction of resources like WordNet (e.g., Indonesian WordNet \citep{noor2011}, Arabic WordNet \citep{elkateb2006,abouenour2013}, and Scottish Gaelic WordNet \citep{bella2020major}) and its multilingual extensions (e.g., MultiWordNet \citet{pianta2002}), as well as in domain-specific lexicons, \textcolor{blue}{such as biomedical ontologies \citep{smith2007obo}}, where precise semantic representation is required. However, expert-driven methods are inherently resource-intensive and do not scale easily to large datasets or a wide range of languages. Their application may therefore be constrained by the availability of domain expertise and the effort required for manual resource construction and validation, limiting their scalability across languages and semantic domains.

\textit{Crowdsourcing} has emerged as an alternative paradigm that leverages contributions from large numbers of non-expert participants, typically native speakers, to collect linguistic data at scale. In NLP, crowdsourcing has been widely adopted for tasks such as \textit{translation} (e.g., using the CrowdCrafting\footnote{\url{https://crowdcrafting.org/}} platform to translate English PWN synsets into Mongolian \citep{ganbold2018}, and similar approaches for creating both the Sinhala WordNet \citep{wijesiri2014} and a Japanese lexicon \citep{lanser2016}), \textit{annotation} (e.g., cleaning the Thesaurus of Modern Slovene \citep{cibej2019} using PyBossa\footnote{\url{https://pybossa.com/}}, enhancing Malayalam WordNet \citep{nair2022} using Google Forms, and constructing the Essex Arabic Summaries Corpus (EASC) \citep{elHaj2015}), and \textit{lexical data collection} (e.g., collecting missing lexical items to address error correction in the Slovene lexicon \cite{gantar2011}, and sense inventory generation via Amazon Mechanical Turk (MTurk) \citet{biemann2010}). These approaches offer clear advantages in terms of efficiency and coverage. By engaging native speakers, crowdsourcing can capture language use as it occurs in practice, including culturally specific and colloquial expressions that may be overlooked in expert-curated resources. It also provides a viable pathway for collecting data in \textit{low-resource} languages, where expert availability is limited. Nevertheless, crowdsourcing introduces challenges related to data quality and consistency. Variability in annotator expertise, interpretation, and attention can lead to noisy or inconsistent outputs, necessitating robust quality control mechanisms such as inter-annotator agreement measures and expert validation. Furthermore, the design of crowdsourcing tasks is non-trivial, particularly when the goal is to elicit fine-grained semantic distinctions or identify lexical gaps, which require careful formulation and guidance.

Despite the complementary strengths of expert-driven and crowdsourcing approaches, existing methods exhibit several common limitations. A major limitation is the lack of \textit{systematic frameworks} for identifying lexical gaps. In many cases, gaps are detected incidentally during translation or annotation processes rather than through dedicated methodologies designed to capture untranslatability. Additionally, most approaches adopt a \textit{unidirectional} perspective, typically mapping from a source language to a target language, which fails to account for asymmetries in cross-lingual relationships. This can result in incomplete representations of lexical diversity, as gaps that emerge in the \textit{reverse direction} remain unobserved. Another limitation concerns the widespread reliance on \textit{pivot} languages, particularly English, in multilingual resource construction. While \textit{pivot-based} approaches simplify alignment across languages, they introduce structural \textit{biases} that favor the conceptual system of the pivot language. This can lead to the omission of language-specific concepts and reduce the representational fidelity of multilingual resources. The problem is further compounded in \textit{low-resource languages}, where limited data availability and the \textit{absence of tailored methodologies} hinder the systematic documentation of lexical diversity.

\textit{Automated} approaches, including those based on machine learning and LLMs, have recently been explored as a means to scale the construction of lexical resources. While these methods offer efficiency and broad coverage, they often fail to capture the linguistic nuances and cultural specificities inherent in non-English languages, particularly in semantic domains rich in lexical diversity, such as food or kinship-related terminology. This limitation has also been highlighted in previous research examining lexical and conceptual variation in kinship terminology across Arabic, Malayalam, and Mongolian \citep{khishigsuren2022}. Consequently, the datasets produced by these methods may lack the accuracy and depth required for effective NLP applications, particularly in the context of low-resource languages \citep{batsuren2019cognet,batsuren2019building}.

Overall, current approaches to building lexical-semantic resources provide valuable contributions but remain insufficient for \textit{systematically} capturing lexical diversity and cross-lingual lexical gaps. These limitations highlight the need for a more innovative, efficient, and systematic approach to identifying and documenting a wider spectrum of lexical gaps. Such an approach would be instrumental in creating high-quality, diversity-aware datasets, thereby advancing the effectiveness of cross-lingual NLP applications.

\section{Methodology: A Hybrid Framework for Capturing Lexical Diversity}
\label{secMethod}

\subsection{Overview of the Framework}

This work introduces a hybrid framework designed to systematically capture lexical diversity and identify cross-lingual lexical gaps by integrating \textit{expert-driven} and \textit{crowdsourcing} methodologies. To address the limitations of existing approaches—such as \textit{unidirectional} mappings, \textit{English-centric} pivoting, and \textit{incomplete representations} of linguistic diversity—the proposed framework combines complementary paradigms to achieve both high data quality and broad cross-linguistic coverage. It is structured as a pipeline comprising three core stages: \textit{task generation}, \textit{data collection}, and \textit{validation}. Although these stages are common to both expert-based and crowd-based components, their implementation varies according to contributor expertise and task complexity. The pipeline establishes a consistent workflow in which lexical items and their meanings are defined, evaluated for equivalence or absence across languages, and subsequently validated to ensure reliability and consistency.

The process begins with \textit{task generation}, in which lexical entries are constructed as structured tuples, typically consisting of a \textit{word} and its \textit{corresponding gloss}. These entries are derived from existing lexical resources, particularly the Universal Knowledge Core (UKC), a large multilingual lexical resource that, to our knowledge, is the only resource explicitly modeling language-specific words, concepts, and cross-lingual lexical gaps \citep{giunchiglia2017understanding,giunchiglia2018one}. The UKC provides a \textit{concept-centered representation} of lexical knowledge across languages. By grounding tasks in a shared conceptual hierarchy, the framework ensures that cross-linguistic comparisons are semantically meaningful rather than purely lexical.

The second stage, \textit{data collection}, focuses on identifying equivalent lexicalizations and lexical gaps. Depending on the framework component, this task is carried out by domain experts or native speakers engaged through crowdsourcing. Contributors assess whether a given concept is lexicalized in the target language and provide the corresponding term when available; otherwise, it is marked as a \textit{lexical gap}. This \textit{bidirectional} exploration of lexicalization reveals asymmetries in cross-lingual mappings that are often overlooked in traditional approaches.

\textcolor{blue}{In this study, a \textit{lexical gap} is operationally defined as the absence of a conventionalized lexical expression in the target language (TL) that adequately represents the source concept while preserving its defining semantic features. We distinguish between three cases: (i) \textit{lexical equivalence}, where an established \textit{single-word} or \textit{multiword} lexical expression conveys the intended concept; (ii) \textit{descriptive equivalence}, where the concept can be expressed through a compositional phrase or paraphrase but lacks an established lexicalization; and (iii) \textit{lexical gaps}, where no conventionalized lexical equivalent is identified in the TL. Note that, descriptive equivalence does not preclude the existence of a lexical gap, as the ability to express a concept does not necessarily imply that it is lexicalized in the TL. Accordingly, multiword expressions are accepted as valid lexical equivalents when they function as established lexical units, whereas ad hoc \textit{descriptive phrases} and \textit{semantically approximate} translations are not considered direct lexical equivalents. For example, the Arabic term \textarabic{خالة} (\textit{khāla}, “mother's sister”) can be rendered in English as \textit{maternal aunt}. However, the availability of such an expression does not, in itself, establish lexical equivalence; its conventionalized status and semantic precision must also be considered. During annotation, contributors evaluate candidate expressions against the source concept and its corresponding gloss, while ambiguous cases undergo expert linguistic validation to determine whether the proposed expressions constitute genuine lexicalizations or merely descriptive approximations. This operational distinction ensures that identified lexical gaps reflect cross-linguistic differences in lexicalization rather than an inability to communicate the underlying concepts.}

The final stage, \textit{validation}, ensures data quality through a combination of automated and manual procedures. It operates at multiple levels, including lexical verification, conceptual consistency, and inter-annotator agreement (IAA). By integrating expert review with statistical agreement measures, the framework reduces noise commonly associated with large-scale data collection while preserving scalability.

\subsection{Expert-Sourcing Component}
The expert-sourcing component constitutes the \textit{top-down} aspect of the framework, leveraging the expertise of linguists and domain specialists to ensure high-quality identification of lexical gaps. It is particularly suited for tasks requiring fine-grained semantic distinctions and rigorous conceptual validation, where automated or crowd-based approaches may lack sufficient precision.

\begin{figure}[h]
    \centering
    \includegraphics[scale=0.48]{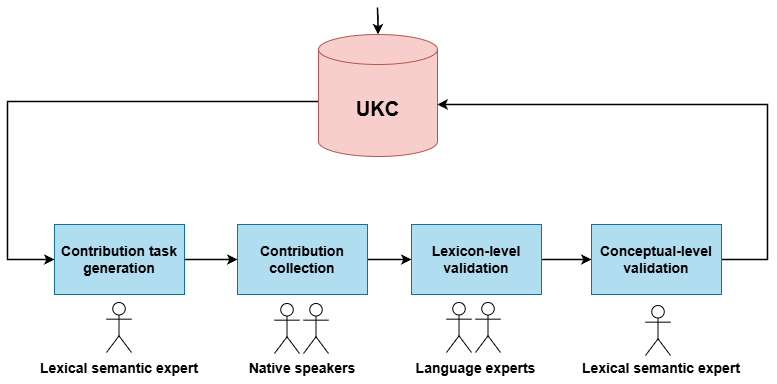}
    \caption{Methodology macro-steps and data sources \citep{Khalilia2023}}
    \label{methodology_macrosteps}
\end{figure}

The process, illustrated in \Cref{methodology_macrosteps}, begins with the design of \textit{contribution tasks} that guide experts in identifying lexical equivalences and gaps. Each task is based on \textit{source-language} entries, typically extracted from structured resources such as the UKC, and represented as pairs of \textit{lexical items} and \textit{glosses}. This representation ensures that contributors focus on meaning rather than surface forms; the inclusion of glosses further reduces ambiguity and provides a consistent semantic reference across languages.

During the \textit{collection phase}, experts evaluate each source entry with respect to a target language, determining whether an equivalent lexical item exists. Identified \textit{equivalents} are recorded along with relevant linguistic information, while absent equivalents are explicitly marked as \textit{lexical gaps}. This systematic process yields datasets that capture both lexicalizations and gaps, providing a more comprehensive representation of cross-lingual semantics.

A key strength of the expert-sourcing component is its multi-level validation process. At the \textit{lexicon level}, contributions are reviewed for correctness, consistency, and adherence to linguistic norms by verifying collected lexical items, resolving ambiguities, and correcting errors. At the \textit{concept level}, validation focuses on ensuring the semantic coherence of identified gaps and \textit{newly} introduced concepts, particularly in \textit{borderline} cases where equivalence is unclear. This stage is crucial for distinguishing genuine semantic gaps from artifacts of translation or interpretation; it may also involve introducing \textit{new concepts} absent from the original resource, thereby enriching the conceptual space and enhancing the representation of linguistic diversity. This iterative refinement ensures that the resulting datasets are both accurate and semantically robust.

Despite its strengths, expert-sourcing is inherently limited in \textit{scalability} due to the time and effort required for manual annotation, making it most suitable for targeted domains or as a complementary component within a broader framework. In the proposed methodology, it functions as a high-precision mechanism that establishes a reliable foundation for identifying lexical diversity.

\subsection{Crowdsourcing Component}

The crowdsourcing component complements the expert-driven approach by facilitating large-scale data collection through the participation of native speakers. This bottom-up methodology is especially effective in capturing linguistic diversity across a broad spectrum of languages, particularly \textit{low-resource} languages where expert availability remains limited.

The incorporation of crowdsourcing is motivated by the need to address the scalability limitations of expert-based methods while preserving sensitivity to language-specific and cultural nuances. Native speakers possess implicit linguistic knowledge that may not be fully represented in formal linguistic resources, making them valuable contributors for identifying lexical gaps and equivalent expressions.

\begin{figure}[h]
    \centering
    \includegraphics[scale=0.88]{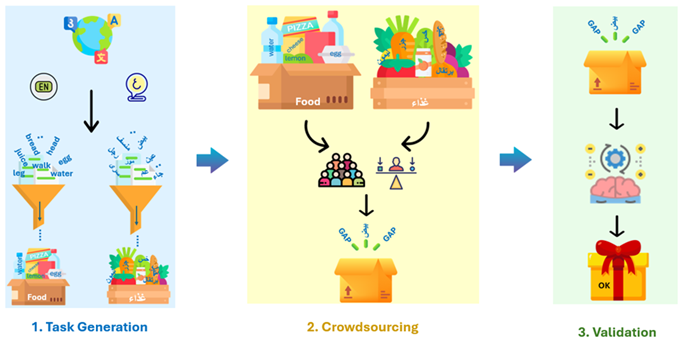}
    \caption{Crowdsourcing Methodology Steps}
    \label{crowdsourcing_methodology_macrosteps}
\end{figure}

The crowdsourcing workflow follows the crowdsourcing methodology demonstrated in our previous study \cite{Khalilia2025crowdsourcing}. The methodology comprises of three main steps: \textit{task generation}, \textit{contribution collection}, and \textit{validation}, as illustrated in \Cref{crowdsourcing_methodology_macrosteps}. Unlike the expert-driven approach, the tasks are designed to remain accessible to non-expert participants while preserving meaningful semantic distinctions. Each task presents lexical entries from a source language (SL) alongside corresponding entries from a target language (TL), allowing participants to assess equivalence relationships. 

A distinguishing feature of the proposed methodology is its \textit{bidirectional} design. Rather than relying on a \textit{unidirectional} source-to-target mapping, the framework examines lexical relationships in both directions for each language pair. This design enables the identification of \textit{asymmetric lexical gaps}, whereby a concept may be lexicalized in one language but lack a corresponding lexicalization in the other. Moreover, by avoiding reliance on a \textit{pivot} language such as English, the approach reduces potential language-centric bias and better preserves language-specific lexical and conceptual distinctions.

The crowdsourcing methodology incorporates a three-phase quality-control process. In the \textit{pre-collection} phase, contributors are screened through qualification tests to assess their linguistic proficiency and suitability for the task. During the \textit{collection} phase, annotation quality is monitored through attention-check questions and task-completion times to identify inattentive or inconsistent responses. In the \textit{post-collection} phase, the resulting annotations are validated using inter-annotator agreement measures, particularly Krippendorff's Alpha, complemented by expert review of uncertain or borderline cases. Together, these stages provide a systematic quality-control framework that supports scalable data collection while maintaining the reliability and semantic accuracy of the resulting annotations.


Overall, the crowdsourcing component provides a scalable approach to capturing lexical diversity, particularly in underrepresented languages and semantic domains. Combined with expert validation, it supports the construction of high-quality, diversity-aware LSRs.

The crowdsourcing experiments reported in this study were conducted using \textit{LingoGap}, a dedicated web-based platform developed in our previous work to facilitate the systematic identification of lexical gaps and cross-lingual lexical equivalences \citep{Khalilia2025crowdsourcing}. The platform operationalizes the crowdsourcing methodology through structured and user-friendly workflows that support task creation and distribution, contributor interaction, data collection, and validation. It also incorporates several quality-control mechanisms, including qualification tests, attention checks, task-completion-time monitoring, and inter-annotator agreement analysis. 

\section{Experimental Setup}
\label{secExperimentalSetup}
\subsection{Languages and domains}

The experiments evaluated the proposed hybrid framework across multiple languages, language families, and semantic domains to assess its ability to capture linguistic diversity and identify cross-lingual lexical gaps. The setup combined expert-sourcing and crowdsourcing settings and included both low-resource and high-resource languages.

The \textit{selected languages} included Modern Standard Arabic, English, Persian, Turkish, Maba, seven Arabic dialects, and three Indonesian regional languages (Javanese, Banjarese, and Standard Indonesian). These languages were chosen to maximize linguistic and cultural diversity, with particular emphasis on underrepresented low-resource languages and dialects.

\textcolor{blue}{The experiments focused primarily on kinship terminology, a semantic domain characterized by \textit{substantial} lexical and cultural diversity across languages. Kinship systems vary considerably in how they encode dimensions such as gender, lineage, generation, and relative age, often reflecting culture-specific conceptual distinctions that lack direct lexical equivalents in other languages. To extend the investigation beyond this culturally diverse domain and address the historical over-representation of Western, Educated, Industrialized, Rich, and Democratic (WEIRD) populations in behavioral research \citep{henrich2010}, we further examined basic-level categories across eight linguistically and culturally diverse languages: Arabic, Persian, Turkish, Indonesian, Javanese, Banjarese, Urdu, and Punjabi.}

\textcolor{blue}{The \textit{expert-sourcing} experiments presented in this study comprise both previously published and newly collected datasets. The kinship datasets covering seven Arabic dialects and three Indonesian languages, originally reported by \citet{Khalilia2023}, are incorporated as established, expert-validated resources to support the evaluation of the expert-sourcing component within the proposed \textit{unified hybrid framework}. Their inclusion enables a \textit{broader assessment} of the methodology across different languages and semantic domains while facilitating comparisons with the crowdsourcing approach. Furthermore, the present study extends expert-sourcing beyond the kinship domain, characterized by \textit{substantial} lexical diversity, to \textit{basic-level categories}, which are generally expected to exhibit relatively \textit{limited} lexical diversity. These additional experiments involve newly recruited participants and independently collected datasets across eight languages, providing further empirical evidence of cross-linguistic lexical variation.}


The \textit{crowdsourcing} experiments were conducted in both \textit{bilingual} and \textit{monolingual} settings. The bilingual experiments investigated three language pairs: Arabic--Persian, English--Persian, and English--Turkish, whereas the monolingual experiments mapped language-independent kinship concepts to lexical items in Turkish, Persian, and Maba. In the bilingual settings, the framework was applied \textit{bidirectionally} to identify lexical gaps in both \textit{SL-to-TL} and \textit{TL-to-SL} directions.


The experiments also varied in terms of lexical resource availability. While some languages benefited from existing lexical databases, others required the use of linguistic corpora, community-based knowledge, or direct elicitation from native speakers. These differences enabled the proposed framework to be evaluated under diverse, realistic multilingual conditions, demonstrating its applicability across languages with varying levels of resource availability.

\subsection{Data collection settings}

Data collection followed the proposed hybrid methodology, combining expert annotation and crowdsourced contributions from native speakers. Lexical entries were represented as \textit{(lexical item, gloss)} tuples to ensure contributors evaluated semantic meanings rather than isolated words.

In \textit{expert-sourcing} experiments, datasets\footnote{Datasets include \emph{concepts}, ``which are language-independent units that act as bridges across languages. Each concept must be lexicalized by at least one language to be represented in the concept layer'' \citep{giunchiglia2021}} were derived from the Universal Knowledge Core (UKC) and other lexical-semantic resources, organized into spreadsheets, and distributed to native speakers and language experts. Contributors assessed whether the source concepts had lexicalizations in the target language or represented lexical gaps. The resulting annotations were subsequently validated to ensure consistency and correctness. 

\textcolor{blue}{In \textit{crowdsourcing} experiments, data collection was conducted through the LingoGap platform, following the \textit{systematic annotation} and \textit{quality-control procedures} introduced by \citet{Khalilia2025crowdsourcing}. Participants independently completed \textit{microtasks} organized by semantic domain and language pair, evaluating source-language lexical entries represented as \textit{word--gloss} tuples against the target language. For each entry, contributors selected one of three response options: (i) an \textit{equivalent lexical item} in the target language, (ii) a \textit{lexical gap}, or (iii) \textit{uncertainty} (``\textit{do not know}''). When an appropriate equivalent was absent from the predefined candidate list, contributors could manually provide one through a dedicated form within LingoGap.}

\textcolor{blue}{To ensure annotation reliability, prospective crowdworkers underwent language proficiency tests, while annotation consistency was assessed using Krippendorff's Alpha \citep{krippendorff2011}, with a minimum IAA threshold of 0.70. This metric was selected because it accounts for \textit{chance agreement} among multiple annotators and provides a robust measure of annotation consistency. Additional quality-control mechanisms, including attention-check questions and task-completion-time monitoring, were employed to identify potentially unreliable contributions. Completion time was defined as the time taken by a contributor to answer an individual question within a crowdsourcing task. Responses with completion times substantially shorter or longer than the contributor's average were flagged as potential outliers and excluded when deemed unreliable. Furthermore, assigning the same task to multiple contributors enabled IAA calculation and facilitated the identification of ambiguous or disputed annotations.}

\textcolor{blue}{The collected annotations underwent cross-validation by native speakers, whereby each group of crowdworkers reviewed the annotations produced by another group, followed by expert verification of unresolved cases. For example, in the English--Turkish kinship experiment, the Turkish terms \textit{dede} and \textit{büyükbaba}, both meaning ``grandfather'', were ultimately determined not to constitute precise lexical equivalents of the more specific concept ``paternal grandfather'', despite initially being proposed as equivalents by crowdworkers. Consequently, this concept was classified as a lexical gap in Turkish. Newly identified concepts were also subjected to conceptual-level validation before their incorporation into the UKC. This multi-stage procedure combined the scalability of crowdsourcing with the precision of expert validation, enhancing the reliability of linguistic judgments while preserving language-specific semantic distinctions.}

\begin{figure}[ht]
    \centering
    \includegraphics[width=0.7\textwidth]{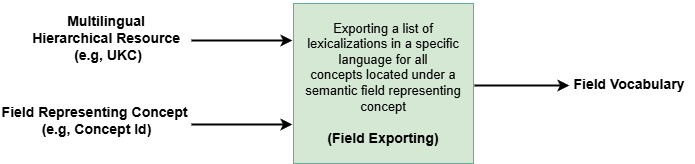}
    \caption{Semantic field retrieving method for English.}
    \label{fig:UKC:SF:retrieving:method}
\end{figure}

The input datasets varied in size depending on the semantic domain and language pair. Lexical items were extracted from existing lexical resources, dictionaries, and corpora using semantic-field retrieval techniques. In the English--Persian kinship study, English kinship terms were extracted from the UKC using its built-in Exporter tool. As illustrated in \Cref{fig:UKC:SF:retrieving:method}, the tool retrieves lexicalizations associated with one or more concepts representing a specified semantic field (e.g., kinship) from the corresponding language-specific lexicon in the UKC.

\begin{figure}[ht]
    \centering
    \includegraphics[width=0.7\textwidth]{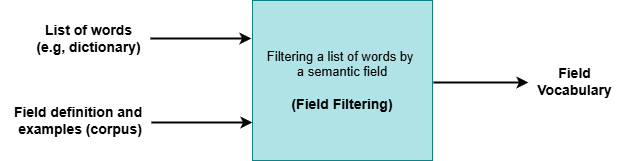}
    \caption{Semantic field retrieving method for Arabic.}
    \label{fig:arabic:SF:retrieving:method}
\end{figure}

In the Arabic--Persian study, the limited coverage of high-quality Arabic lexical resources, such as the UKC and WordNet, particularly with respect to kinship terminology, required the use of an AraBERT-based semantic filtering method. This method was employed to identify and extract relevant kinship terms from an online Arabic dictionary, as illustrated in \Cref{fig:arabic:SF:retrieving:method}.

\begin{figure}[ht]
    \centering
    \includegraphics[width=0.7\textwidth]{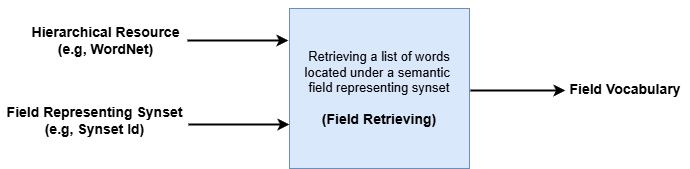}
    \caption{Semantic field retrieving method for Persian and Turkish.}
    \label{fig:WN:SF:retrieving:method}
\end{figure}

Similarly, the Persian kinship datasets used in the two experiments and the Turkish kinship dataset used in the English--Turkish experiment were extracted from their respective WordNets, namely FarsNet \citep{montazery2010automatic} and KeNet \citep{bakayetal2021turkish}. A custom Python script was developed to retrieve relevant lexical entries following the methodology illustrated in \Cref{fig:WN:SF:retrieving:method}. In contrast, for the kinship concepts--Maba experiment, lexical data were collected through direct elicitation from bilingual native speakers, given the limited availability of comprehensive digital lexical resources for Maba, a low-resource language.

Overall, the data collection procedures were designed to maximize linguistic coverage while maintaining annotation reliability. By integrating structured task design, multiple validation stages, and platform-supported quality-control mechanisms, the proposed methodology facilitated the construction of diversity-aware lexical datasets across languages with varying levels of resource availability.

\subsection{Evaluation criteria}

The proposed framework was evaluated with respect to both the quality of the collected data and the effectiveness of the methodology in identifying lexical gaps and equivalent lexicalizations. The evaluation criteria were designed to assess annotation reliability, semantic consistency, and lexical coverage across languages and semantic domains.

For the \textit{crowdsourcing experiments}, the three-phase quality-control process described in \Cref{secMethod}, with IAA serving as the primary measure of annotation reliability. Alpha was used because it accommodates multiple annotators and missing values and is well suited to categorical annotation tasks. Agreement analysis served two purposes: \textit{first}, to identify and exclude unreliable contributors following the pilot tasks; and \textit{second}, to assess annotation reliability for each crowdsourcing task during dataset validation. Tasks with Alpha values below the predefined threshold were reassigned to replacement workers, while annotations that did not achieve complete agreement were subsequently reviewed by a \textit{linguistic expert}. This procedure combined quantitative agreement assessment with expert semantic validation to ensure the reliability and quality of the resulting annotations.

A representative example is provided by the \textit{Arabic$\rightarrow$Persian kinship} experiment. During worker filtering, contributors who failed the ACQs were automatically excluded before IAA was calculated. For instance, in \textit{Task 1} of the group of crowdworkers, one worker failed an ACQ and was therefore excluded from the analysis. The remaining two workers subsequently achieved an Alpha of~0.85, indicating a high level of agreement. In addition, responses completed within only 3--6~seconds, substantially shorter than the typical completion time of 85--125~seconds, were treated as outliers and excluded prior to the final agreement analysis.

Similarly, high levels of IAA were observed across the remaining crowdsourcing experiments. For example, in the \textit{English$\rightarrow$Turkish kinship} experiment, the crowdsourcing tasks achieved an average Alpha of~0.94. This value exceeded the predefined acceptance threshold, and the corresponding annotations therefore proceeded to expert verification.

The \textit{expert-sourcing methodology} was evaluated through a systematic validation process that emphasized the correctness and semantic quality of the collected lexicalizations, lexical gaps, and newly proposed concepts. It employed a two-level validation procedure, at the \textit{lexical level}, all collected lexicalizations and identified lexical gaps were independently reviewed by language experts possessing native proficiency and expertise in lexical semantics. Incorrect lexicalizations were either replaced with the appropriate terms or reclassified as lexical gaps, whereas incorrectly identified gaps were resolved by providing the corresponding lexicalization together with supporting linguistic evidence, such as dictionaries, lexical resources, or attested language usage. At the \textit{conceptual level}, newly proposed concepts and semantically ambiguous cases underwent further evaluation by the UKC system manager, an expert in lexical semantics, before their incorporation into the multilingual concept hierarchy.

\textcolor{blue}{During expert validation, particular attention was given to distinguishing established \textit{lexical equivalents} from \textit{descriptive paraphrases} and \textit{semantically approximate} expressions. Candidate lexicalizations were assessed based on their semantic correspondence with the source concept and their status as conventionalized lexical expressions in the target language. Where necessary, dictionaries, existing lexical resources, and attested language usage were consulted to resolve ambiguous cases. Expressions that failed to preserve the defining semantic features of the source concept or lacked conventionalized status in the target language were not accepted as direct lexical equivalents.}


\subsection{\textcolor{blue}{Human Contributors}}
\label{ContSec}

\textcolor{blue}{The expert-sourcing and crowdsourcing experiments involved native-speaking contributors and linguistic validators from diverse linguistic and academic backgrounds. This section outlines the recruitment and selection procedures, participant characteristics, sample sizes, and validation responsibilities across the investigated languages and experimental settings.}

\subsubsection{\textcolor{blue}{Participant Recruitment and Selection}}
\textcolor{blue}{The recruitment of experts and crowdworkers depends on the requester responsible for conducting the experiment and collecting diversity-aware lexical data. The requester is responsible for identifying and recruiting suitable contributors while ensuring the quality and reliability of the collected data, which is a fundamental objective of our proposed methodology. To achieve this, we adopt a \textit{progressive recruitment strategy} consisting of three main stages:}

\begin{enumerate}
    \item \textit{\textcolor{blue}{Recruitment through personal and institutional networks:}} \textcolor{blue}{Initially, we seek linguistically proficient contributors among our relatives, friends, colleagues, teachers, students, and other individuals within our personal or institutional networks. The primary selection criterion is contributors' linguistic proficiency and suitability for the specific experimental tasks.}
    \item \textit{\textcolor{blue}{Expansion to broader networks:}} \textcolor{blue}{If a sufficient number of qualified contributors cannot be identified through the initial recruitment stage, we expand our search to broader networks, including individuals recommended by our existing contacts, such as friends, colleagues, relatives, teachers, and students. This approach allows us to reach additional qualified contributors beyond our immediate networks.}
    \item \textit{\textcolor{blue}{Recruitment through crowdsourcing platforms:}} \textcolor{blue}{If the first two stages do not yield a sufficient number of suitable contributors, we consider established crowdsourcing platforms, such as DataScientia, Prolific, or other platforms that support integration with external web applications, including LingoGap. LingoGap, on the other hand, is our dedicated tool for collecting and validating diversity-aware lexical data across source and target languages.}
    
\end{enumerate}

\textcolor{blue}{In this study, we successfully recruited a sufficient number of qualified contributors through personal and institutional networks, particularly among friends and colleagues, without requiring external crowdsourcing platforms. Regardless of the recruitment strategy, all contributors undergo systematic quality-control procedures \textit{before}, \textit{during}, and \textit{after} the experiments to assess their linguistic proficiency, annotation reliability, and the overall quality of the collected data. Our recruitment strategy prioritizes individuals willing to participate \textit{voluntarily} in linguistic research without financial compensation. However, when sufficient volunteers are unavailable, the requester may consider paid crowdsourcing platforms, where compensation typically depends on task complexity. For instance, simple microtasks, such as comparing two lexical items, may be compensated at approximately USD 0.10 per task.}

\textcolor{blue}{In \textit{exceptional cases}, alternative recruitment and data-collection strategies may be necessary. For example, in our experiment on kinship terminology in Maba, a low-resource, largely non-digitized language with limited linguistic resources and no readily accessible pool of online crowdworkers, conventional recruitment and online crowdsourcing approaches were not feasible. Therefore, we adopted a \textit{fieldwork-based} approach to collect linguistic data directly from knowledgeable native speakers. Overall, our recruitment strategy seeks to balance \textit{linguistic proficiency, data quality, contributor availability, and scalability}. Although recruitment through personal and institutional networks may introduce \textit{selection bias} and limit participant representativeness, systematic quality-control procedures help enhance annotation reliability. Nevertheless, these procedures do not eliminate potential sampling bias or \textit{fully} address limitations in the generalizability of the findings.}

\subsubsection{\textcolor{blue}{Participant Characteristics and Sample Sizes}}

\textcolor{blue}{A total of 40 participants and 18 linguistic validators were recruited across the expert-sourcing and crowdsourcing experiments. Of these, 18 native-speaking contributors and 13 linguistic validators participated in the expert-sourcing experiments, while the remaining 22 contributors and 5 validators participated in the crowdsourcing experiments.}

\textcolor{blue}{To ensure transparency in the experimental design, we distinguish between \textit{participant sample sizes} and \textit{lexical sample sizes}, with the latter referring to \textit{the number of lexical entries or concepts investigated in each experiment}. In the \textit{expert-sourcing} experiments, native-speaking contributors examined a shared conceptual inventory organized into domain-specific subdomains, with one task assigned to each subdomain (e.g., a task covering the ``grandparents'' subdomain within the kinship domain). Each investigated language or dialect was represented by one native-speaking contributor, whose annotations were subsequently subjected to linguistic expert validation.}

\textcolor{blue}{In the \textit{crowdsourcing} experiments, multiple qualified native speakers independently annotated the same lexical entries, enabling the assessment of annotation reliability through IAA. The number of contributors varied depending on the language pair, contributor availability, and experimental setting. Specifically, the \textit{bilingual} kinship experiments involved groups of three to four retained crowdworkers per translation direction, while the \textit{monolingual} experiments involved three to four native-speaking contributors per target language.}

\textcolor{blue}{The following subsections provide detailed information on participant counts before and after quality-based filtering, the linguistic and academic backgrounds of contributors and validators, and the lexical sample sizes and task configurations for each experiment.}

\textbf{\textcolor{blue}{Expert-sourcing experiments}}

\begin{enumerate}
    \item \textbf{\textcolor{blue}{Lexical diversity in kinship across seven Arabic dialects.}}
    \textcolor{blue}{Seven experiments, one for each Arabic dialect, were conducted to investigate lexical diversity and identify lexical gaps in the kinship domain. For each experiment, a dataset of kinship concepts was extracted from the UKC and organized into a spreadsheet, serving as input to the diversity-aspect collection phase. The dataset comprised 184 language-independent kinship concepts, representing meanings shared across languages within the UKC's multilingual conceptual framework, which encompasses approximately 2,300 languages.
    The UKC organizes these 184 kinship concepts into six semantic subdomains, each comprising concepts associated with a specific kinship relationship. The dataset was therefore structured into six spreadsheet sheets, each corresponding to one subdomain: \textit{Grandparents} (19 concepts), \textit{Grandchildren} (27 concepts), \textit{Siblings} (21 concepts), \textit{Uncles/Aunts} (27 concepts), \textit{Nephews/Nieces} (33 concepts), and \textit{Cousins} (57 concepts).}    
    \begin{enumerate}
        \item \textbf{\textcolor{blue}{Participants:}} \textcolor{blue}{Seven native speakers, one representing each Arabic dialect, contributed to this experiment. Regarding their sociolinguistic backgrounds, all participants hold at least a master's degree and were born and received their education, at least through secondary school, within their respective native-speaking communities. Their linguistic backgrounds are detailed below:}
                \begin{enumerate}
                    \item \textit{\textcolor{blue}{Participant 1:}} \textcolor{blue}{A native speaker of Algerian Arabic with good proficiency in English.}
                    \item \textit{\textcolor{blue}{Participant 2:}} \textcolor{blue}{A native speaker of Egyptian Arabic with good proficiency in English.}
                    \item \textit{\textcolor{blue}{Participant 3:}} \textcolor{blue}{A native speaker of Tunisian Arabic with good proficiency in English and French.}
                    \item \textit{\textcolor{blue}{Participant 4:}} \textcolor{blue}{A native speaker of Gulf Arabic with good proficiency in English and Palestinian Arabic.}
                    \item \textit{\textcolor{blue}{Participant 5:}} \textcolor{blue}{A native speaker of Moroccan Arabic with good proficiency in English and Italian.}
                    \item \textit{\textcolor{blue}{Participant 6:}} \textcolor{blue}{A native speaker of Palestinian Arabic with good proficiency in Syrian Arabic and English.}
                    \item \textit{\textcolor{blue}{Participant 7:}} \textcolor{blue}{A native speaker of Syrian Arabic with good proficiency in English.}
                \end{enumerate}
        \item \textbf{\textcolor{blue}{Validators:}} \textcolor{blue}{Validation was conducted in two phases. In the \textit{first phase}, lexical items and lexical gaps were validated at the lexicon level by three experts: (i) The author, an Assistant Professor specializing in lexical semantics and computational linguistics, a native speaker of Palestinian Arabic with good proficiency in Syrian Arabic and English; (ii) An Associate Professor (A.F.), a native Arabic speaker and ontologist with over 20 years of experience in lexical semantics and expertise in Arabic dialects, German, and English; and (iii) An Associate Professor (W.Z.) specializing in digital humanities, artificial intelligence, and computational linguistics, a native speaker of Tunisian Arabic with good proficiency in Algerian Arabic, Moroccan Arabic, and English.}
        
        \textcolor{blue}{The validation responsibilities were distributed as follows: the author validated the data collected for Palestinian and Syrian Arabic; A.F. validated the Egyptian and Gulf Arabic data; and W.Z. validated the remaining three dialects: Tunisian, Algerian, and Moroccan Arabic.}
        
        \textcolor{blue}{In the \textit{second phase}, newly identified concepts were reviewed and approved for inclusion in the concept layer of the UKC by the UKC system manager (G.B.), a Full Professor specializing in computational linguistics and lexical semantics, a native speaker of Hungarian with good proficiency in French, Italian, and English.}
        
    \end{enumerate}
    \item \textbf{\textcolor{blue}{Lexical diversity in kinship across three Indonesian languages.}}    \textcolor{blue}{Three expert-sourcing experiments, one for each Indonesian language, were conducted to investigate lexical diversity and identify lexical gaps using the same set of 184 kinship concepts employed in the seven Arabic dialect experiments described above.}   
    \begin{enumerate}
        \item \textbf{\textcolor{blue}{Participants:}} \textcolor{blue}{Three native speakers were recruited, one for each language. All participants were born and completed at least their secondary education within their respective language communities. The participants’ linguistic backgrounds are listed below:}
        \begin{enumerate}
            \item \textit{\textcolor{blue}{Participant 1:}} \textcolor{blue}{a native Indonesian speaker with good command of English, Javanese, and Banjarese.}
            \item \textit{\textcolor{blue}{Participant 2:}} \textcolor{blue}{a native Banjarese speaker with good command of Indonesian and English.}
            \item \textit{\textcolor{blue}{Participant 3:}} \textcolor{blue}{a native Javanese speaker with good command of Indonesian and English.}
        \end{enumerate}
        \item \textbf{\textcolor{blue}{Validators:}} \textcolor{blue}{As in the Arabic dialect experiments, validation was conducted in two phases. In the \textit{first} phase, the lexical items and lexical gaps contributed by native speakers were validated by S.D., a native speaker of Indonesian with good proficiency in all three languages under investigation and a master's degree in computational linguistics. In the \textit{second} phase, newly identified concepts were reviewed and validated at the concept level by G.B., the UKC system manager, who also performed concept-level validation in the experiment on lexical diversity in kinship across Arabic dialects.}
    \end{enumerate}

    \item \textbf{\textcolor{blue}{Lexical diversity in basic-level categories across eight languages}}
    \textcolor{blue}{Eight experiments, one for each of the eight languages (Arabic, Turkish, Persian, Indonesian, Banjarese, Javanese, Urdu, and Punjabi), were conducted to investigate lexical diversity and identify lexical gaps using the same set of 968 basic-level concepts.}
    \begin{enumerate}
        \item \textbf{\textcolor{blue}{Participants:}} \textcolor{blue}{Eight native speakers—one per language, all born and educated within their respective language communities—were recruited as contributors. The participants’ linguistic backgrounds are as follows:}
        \begin{enumerate}
            \item \textit{\textcolor{blue}{Participant 1:}} \textcolor{blue}{a native Arabic speaker with a good command of English.}
            \item \textit{\textcolor{blue}{Participant 2:}} \textcolor{blue}{a native Turkish speaker with a good command of English.}
            \item \textit{\textcolor{blue}{Participant 3:}} \textcolor{blue}{a native Persian speaker with a good command of English and Arabic.}
            \item \textit{\textcolor{blue}{Participant 4:}} \textcolor{blue}{a native Indonesian speaker with a good command of English and Javanese.}
            \item \textit{\textcolor{blue}{Participant 5:}} \textcolor{blue}{a native Banjarese speaker with a good command of Indonesian, Javanese, and English.}
            \item \textit{\textcolor{blue}{Participant 6:}} \textcolor{blue}{a native Javanese speaker with a good command of Indonesian, Banjarese, and English.}
            \item \textit{\textcolor{blue}{Participant 7:}} \textcolor{blue}{a native Urdu speaker with a good command of Punjabi and English.}
    \item \textit{\textcolor{blue}{Participant 8:}} \textcolor{blue}{a native Punjabi speaker with a good command of Urdu and English.}
        \end{enumerate}
        \item \textbf{\textcolor{blue}{Validators:}} \textcolor{blue}{The validation of collected words and gaps was performed by eight linguistic experts.}
        \begin{enumerate}
            \item \textit{\textcolor{blue}{Validator 1:}} \textcolor{blue}{a native Arabic speaker with a PhD in lexical semantics.}
            \item \textit{\textcolor{blue}{Validator 2:}} \textcolor{blue}{a native Turkish speaker and master’s student with good experience in linguistics.}
            \item \textit{\textcolor{blue}{Validator 3:}} \textcolor{blue}{a native Persian speaker and PhD student with good experience in linguistics.}
            \item \textit{\textcolor{blue}{Validator 4:}} \textcolor{blue}{a native Indonesian speaker and master’ s student with good experience in lexical semantics.}
            \item \textit{\textcolor{blue}{Validator 5:}} \textcolor{blue}{a university instructor in a linguistics department who is a native Banjarese speaker.}
            \item \textit{\textcolor{blue}{Validator 6:}} \textcolor{blue}{a university instructor in a linguistics department who is a native Javanese speaker.}
            \item \textit{\textcolor{blue}{Validator 7:}} \textcolor{blue}{a university instructor in a linguistics department who is a native Urdu speaker.}
            \item \textit{\textcolor{blue}{Validator 8:}} \textcolor{blue}{a native Punjabi speaker and PhD student with good experience in lexical semantics.}
        \end{enumerate}
      
    \end{enumerate}

\end{enumerate}


\textbf{\textcolor{blue}{Crowdsourcing experiments}}

      \begin{enumerate}
        \item \textbf{\textcolor{blue}{Lexical diversity in kinship: Bilingual experiments}}
            \begin{enumerate}
                 
                 \item \textit{\textcolor{blue}{English $\rightarrow$ Persian:}} \textcolor{blue}{Volunteers were assigned a single task comprising all 17 English kinship terms, including two ACQs, with a time limit of 45 minutes. Three undergraduate students who were native Persian speakers with strong proficiency in English were recruited as volunteers. All participants were pursuing bachelor's degrees in linguistics at universities in Iran, where Persian is the primary language of instruction. Their native-language backgrounds and academic training in linguistics provided them with a strong foundation in the linguistic and cultural characteristics of Persian. All three participants satisfied the established quality criteria for crowdworker selection and were therefore retained, resulting in an unchanged sample size of three participants before and after the selection process.}
                  
                \item \textit{\textcolor{blue}{Persian $\rightarrow$ English:}} \textcolor{blue}{Volunteers were assigned a single task comprising all 30 Persian kinship terms, including three ACQs, with a time limit of 60 minutes. Three native English-speaking students with good proficiency in Persian were recruited as volunteers from the United Kingdom. All participants had university-level educational backgrounds in different academic disciplines, including medicine, nutrition, and linguistics. Their native-language backgrounds and proficiency in Persian provided them with the linguistic competence necessary for cross-linguistic lexical annotation. All three participants satisfied the established quality criteria for crowdworker selection and were therefore retained, resulting in an unchanged sample size of three participants before and after the selection process.}
                
                \item \textit{\textcolor{blue}{Arabic $\rightarrow$ Persian:}} \textcolor{blue}{Volunteers were assigned two tasks, each comprising 19 Arabic kinship terms and two ACQs, with a duration of 45 minutes per task. Five undergraduate students who were native Persian speakers with strong proficiency in Arabic were initially recruited as volunteers. The participants were pursuing bachelor's degrees in various academic disciplines, including computer science, linguistics, and business administration, at universities in Iran, where Persian is the primary language of instruction. During the quality control process, two participants were excluded based on their performance on the language proficiency test. Consequently, the final number of participants was reduced from five to three.}
                
                \item \textit{\textcolor{blue}{Persian $\rightarrow$ Arabic:}} \textcolor{blue}{Volunteers were assigned a single task comprising all 16 Persian kinship terms, including two ACQs, with a time limit of 45 minutes. Three undergraduate students who were native Arabic speakers with good proficiency in Persian were recruited as volunteers. The participants were pursuing bachelor's degrees in artificial intelligence or linguistics at universities in Lebanon. All three participants met the established quality criteria for crowdworker selection; therefore, the number of participants remained unchanged before and after the selection process (three participants).}
                
                \item \textit{\textcolor{blue}{English $\rightarrow$ Turkish:}} \textcolor{blue}{Volunteers were assigned a single task comprising all 17 English kinship terms, including two ACQs, with a time limit of 45 minutes. Four native Turkish speakers with strong proficiency in English were initially recruited as crowdworkers. All participants were undergraduate students pursuing bachelor's degrees in various academic majors, including mechanical engineering, industrial engineering, computer engineering, and marketing, at universities in Turkey. During the quality control process, one participant was excluded based on the results of an inter-annotator agreement assessment using Krippendorff's alpha and was subsequently replaced by another qualified contributor. Consequently, the final number of retained participants remained four.}
                
                \item \textit{\textcolor{blue}{Turkish $\rightarrow$ English:}} \textcolor{blue}{Volunteers were assigned a single task comprising all 27 Turkish kinship terms, including three ACQs, with a duration of 60 minutes. Three native English-speaking students from the United Kingdom with good proficiency in Turkish were recruited as volunteers. All three participants met the established quality criteria for crowdworker selection and were therefore retained for the experiment.}

            \end{enumerate}
        
        \item \textbf{\textcolor{blue}{Lexical diversity in kinship: Monolingual experiments}}

            \begin{enumerate}
                 
                \item \textit{\textcolor{blue}{Kinship concepts $\rightarrow$ Turkish:}} \textcolor{blue}{The four native Turkish speakers who participated in the English $\rightarrow$ Turkish bilingual kinship experiment also participated in this experiment. Volunteers were assigned seven crowdsourcing tasks, each focusing on the kinship concepts of a specific subdomain, with the exception of the ``cousins'' subdomain, which was divided into two tasks due to its relatively large number of concepts (56 in total). For example, Task 1, which focused on the ``grandparents'' subdomain, comprised 18 source words corresponding to the 18 kinship concepts in this subdomain. Similarly, Task 4, which focused on the ``uncles and aunts'' subdomain, comprised 26 source words corresponding to its 26 kinship concepts.}
                
                \item \textit{\textcolor{blue}{Kinship concepts $\rightarrow$ Persian:}} \textcolor{blue}{Three native Persian speakers who had previously participated in the English $\rightarrow$ Persian (bilingual kinship) experiment also participated in this experiment. Participants were assigned seven crowdsourcing tasks, following the same procedure as in the previous experiment. Each task focused on kinship concepts within a specific subdomain. For example, Task 2, which addressed the ``grandchildren'' subdomain, comprised 27 source words corresponding to the 27 kinship concepts in this subdomain.}
                
                \item \textit{\textcolor{blue}{Kinship concepts $\rightarrow$ Maba:}} \textcolor{blue}{Three native Maba-speaking students with good proficiency in English were recruited as volunteers. The group consisted of two master's students, who contributed to the construction of the Maba kinship dataset, and one undergraduate student. All three participants completed their prior schooling and are currently pursuing their degrees at universities in Chad within Maba-speaking communities, providing them with a strong linguistic and cultural background in Maba. All three participants met the established quality criteria for crowdworker selection; consequently, the number of participants remained unchanged throughout the selection process. Seven crowdsourcing tasks were assigned to the participants, each focusing on the kinship concepts of a specific subdomain. For example, Task 1, which covered the ``grandparents'' subdomain, included 19 source words corresponding to the 19 kinship concepts within this subdomain.}
            \end{enumerate}

    \end{enumerate}

\textbf{\textcolor{blue}{Validation of crowdsourced contributions.}} \textcolor{blue}{As in the expert-sourcing experiments, the validation of the crowdsourced data was conducted in two phases. In the \textit{first phase}, the words and lexical gaps collected by crowdworkers were validated through a native-speaker validation process (\textit{crowdworker-based validation}), followed by \textit{expert-based verification}. Specifically, groups of proficient native-speaking crowdworkers who participated in the crowdsourcing experiments were involved in a \textit{mutual validation} process, in which each group \textit{cross-validated} the contributions of another group. Inter-annotator agreement (IAA) scores were used to assess the consistency and reliability of their judgments. Subsequently, during \textit{expert-based verification}, a bilingual expert reviewed the responses from the crowdworker-based validation stage that did not achieve 100\% IAA. In the \textit{second phase}, newly identified concepts were reviewed and validated at the conceptual level by G.B., the UKC system manager. The linguistic and professional backgrounds of the experts involved in \textit{expert-based verification} are described below.}
        
\textcolor{blue}{For the \textit{English $\rightarrow$ Persian}, \textit{Arabic $\rightarrow$ Persian}, and \textit{kinship concepts $\rightarrow$ Persian} experiments, the identified Persian words and lexical gaps were verified by a native Persian speaker pursuing a Ph.D. in lexical semantics. For the \textit{Persian $\rightarrow$ English} and \textit{Persian $\rightarrow$ Arabic} experiments, the identified English and Arabic words and lexical gaps were reviewed by a university lecturer based in the United Kingdom whose first language is Arabic and who is proficient in both English and Persian. For the \textit{English $\rightarrow$ Turkish}, \textit{Turkish $\rightarrow$ English}, and \textit{kinship concepts $\rightarrow$ Turkish} experiments, the crowdsourced lexical items and gaps were verified by a Turkish university instructor who had been teaching in the United States for more than 20 years. Finally, the identified Maba words and lexical gaps were verified by a native Maba-speaking linguistic expert pursuing a Ph.D. in knowledge graphs.}


\subsection{LLMs as Annotators: Experimental Setup and Evaluation}
\label{secLLMs}

In addition to the human-centered annotation methodology, this study investigated the use of LLMs as annotators for lexical gap identification. The objective was to assess whether state-of-the-art generative AI systems could reliably identify language-specific lexicalizations and culturally grounded semantic distinctions. The \textit{LLM annotation process} involved presenting each model with a set of \textit{SL} lexical items and corresponding \textit{TL} candidates within a specific semantic field. For each item, the model was tasked with determining whether a TL equivalent existed, selecting or proposing an equivalent term when available, or identifying a lexical gap otherwise. All annotations were subsequently verified by linguistic experts. Three LLMs were evaluated: Gemini 2.0 Flash, DeepSeek-V3, and GPT-4o. Each model was provided with a structured prompt template designed to replicate the annotation tasks performed by human contributors.


The evaluation was conducted across five case studies, each comprising 10\footnote{\textcolor{blue}{We conducted three experiments using different prompt configurations: \textit{Experiment~1}: Each prompt contained a single source-language word; \textit{Experiment~2}: Each prompt contained 10~SL words; and \textit{Experiment~3}: Each prompt contained 50~SL words. The annotation results remained consistent across all three configurations. For example, the concept \textit{elder brother} was consistently translated as \textarabic{الأخ الكبير} rather than the culturally specific Gulf Arabic term \textarabic{ابن العود}, regardless of the number of SL words included in each prompt.}}~SL words: \textit{Kinship concepts--Gulf Arabic}, \textit{Kinship concepts--Palestinian Arabic}, \textit{Kinship concepts--Egyptian Arabic}, \textit{Kinship concepts--Algerian Arabic}, and \textit{Kinship concepts--Tunisian Arabic}. The kinship domain was selected because it encompasses numerous culturally specific concepts for which direct lexical equivalents may be unavailable across languages and dialects. The annotations generated by the models were subsequently reviewed and validated by \textit{language experts}, who assessed their semantic correctness and cultural appropriateness.

\footnote{\textcolor{blue}{}}

The results showed that, although the evaluated LLMs frequently generated plausible lexical correspondences, they often failed to recognize culturally specific concepts and lexical gaps, particularly across the investigated Arabic dialects. Rather than explicitly identifying the absence of a direct lexical equivalent, the models tended to generate semantically related approximations or literal translations.

A representative example is provided by the \textit{Kinship concepts--Gulf Arabic} case study. The concept \textit{elder brother} was incorrectly mapped by GPT-4o and Gemini~2.0 Flash to the Arabic expression \textarabic{الأخ الكبير}, a literal translation of the source concept, rather than to the Gulf Arabic lexicalization \textarabic{ابن العود}. Similarly, in the \textit{Kinship concepts--Palestinian Arabic} case study, DeepSeek-V3 mapped the concept \textit{uncle} to the Palestinian Arabic term \textarabic{عم}, which specifically denotes \textit{father's brother}, rather than recognizing that the broader English concept \textit{uncle}, encompassing both \textit{father's brother} and \textit{mother's brother}, constitutes a lexical gap in Palestinian Arabic. These examples illustrate a common tendency among current LLMs to generate plausible translations rather than explicitly identify cases of lexical untranslatability, resulting in semantically inaccurate annotations.


In comparison, human annotators consistently demonstrated greater sensitivity to language-specific conceptual distinctions and culturally embedded knowledge. They were more effective in distinguishing genuine lexical equivalents from lexical gaps and identifying semantically appropriate lexicalizations. Following expert validation, the evaluated LLMs achieved annotation accuracies of~41.5\% for Gemini~2.0 Flash, 40\% for DeepSeek-V3, and 32\% for GPT-4o. These findings indicate that, although current LLMs can support preliminary annotation tasks and assist human annotators, they are not yet sufficiently reliable to replace human-centered methodologies for constructing diversity-aware LSRs. Furthermore, the results highlight the limitations of current LLMs in capturing culturally grounded semantic distinctions and lexical diversity, particularly in low-resource language contexts, underscoring the importance of integrating computational approaches with human linguistic expertise in the development of multilingual LSRs.

\textcolor{blue}{Finally, although the proposed framework enables the systematic construction of diversity-aware LSRs, this study primarily evaluates the \textit{effectiveness} and \textit{reliability} of the resource construction process rather than the impact of these resources on downstream NLP tasks. The machine translation examples illustrate potential semantic challenges associated with lexical gaps, while the LLM experiments assess the ability of \textit{automated systems} to identify such gaps. However, neither provides a controlled evaluation of the impact of diversity-aware LSRs on machine translation or other multilingual NLP tasks. Future work will focus on integrating these resources into multilingual NLP systems and quantitatively \textit{evaluating} their potential contributions to semantic adequacy, cross-lingual alignment, and the preservation of language-specific conceptual distinctions.}

\section{Results}
\label{secResults}
\subsection{Expert-Sourced Results}

The expert-sourcing experiments demonstrate that the proposed methodology effectively identifies lexical gaps and uncovers language-specific conceptual distinctions across diverse linguistic settings. The studies reveal considerable variation in lexicalization patterns, even among closely related languages and dialects, underscoring the importance of explicitly modeling linguistic diversity in multilingual lexical resources.

The first study investigated kinship terminology across seven Arabic dialects: Egyptian, Algerian, Moroccan, Palestinian, Syrian, Gulf, and Tunisian Arabic. The experiment produced 180 lexicalizations, identified 1,108 lexical gaps, and discovered 19~previously undocumented concepts that were subsequently formalized and incorporated into the multilingual concept hierarchy. These newly identified concepts were concentrated in semantically rich subdomains such as siblings, cousins, and grandchildren. For example, the concept \textarabic{أخت لأم} ``\textit{maternal sister}'' was identified as a new concept lexicalized in both the Syrian and Palestinian dialects but absent from the existing multilingual concept hierarchy. Rather than representing a simple lexical variant, this concept distinguishes a sister who shares the same mother, illustrating how Arabic dialects encode kinship relations with a finer semantic granularity than previously represented in existing lexical resources.

The results further demonstrate substantial lexical diversity among dialects traditionally regarded as variants of the same language. Egyptian Arabic, for example, exhibited lexical distinctions that were absent from other dialects, while Gulf and Syrian Arabic introduced additional culturally specific conceptualizations. A representative example is the Egyptian lexical item \textarabic{أبله}, meaning ``\textit{elder sister}''. Although commonly used in Egyptian Arabic, no equivalent lexicalization was identified in the Palestinian, Algerian, or Moroccan dialects, where the same concept is typically expressed using more general sibling terms or descriptive expressions. Accordingly, the UKC represents \textarabic{أبله} as a dialect-specific lexicalization linked to a shared concept while explicitly recording lexical gaps for dialects in which no equivalent lexical item exists. Overall, the relatively limited lexical overlap across dialects suggests that dialectal variation extends beyond phonological differences to encompass deeper semantic and conceptual distinctions.

A second expert-sourcing study examined kinship terminology across three Indonesian languages: Indonesian, Javanese, and Banjarese. The study produced \textcolor{blue}{40~lexicalizations}, identified \textcolor{blue}{512~lexical gaps}, and uncovered three previously undocumented concepts. Notably, all three concepts originated from Banjarese and captured distinctions related to the birth order of parental siblings: \textit{julak} (``\textit{the oldest sibling of a parent}''), \textit{angah/tangah} (``\textit{a middle-ranking older sibling of a parent}''), \textit{gulu} (``\textit{the second-oldest sibling of a parent}''). These findings demonstrate that lexical diversity often reflects culturally embedded conceptual systems. While Indonesian and Javanese exhibited comparatively broader lexical categories, Banjarese encoded kinship relations with greater semantic specificity. Such distinctions are rarely represented in conventional multilingual lexical resources and would likely remain undetected using translation-based approaches alone.

Finally, the methodology was further evaluated by translating basic-level concepts into eight languages: Arabic, Persian, Turkish, Indonesian, Javanese, Banjarese, Urdu, and Punjabi. Across \textcolor{blue}{968~concepts}, the study identified 187~lexical gaps and collected~7,557 lexicalizations. Persian exhibited the highest number of lexical gaps~(65), whereas Banjarese had the fewest~(12). These findings reveal substantial cross-linguistic variation even among basic-level concepts, which are often assumed to be universally lexicalized. Contrary to our initial expectations that basic-level categories would not exhibit lexical gaps, several common concepts, such as ``\textit{cow}'', ``\textit{bake}'', and ``\textit{write}'', were identified as lexical gaps in Persian. For instance, the Persian term \textarabic{گاو} refers to ``\textit{both male and female domestic cattle}'', without distinguishing between them, while \textarabic{پختن} encompasses both ``\textit{cooking}'' and ``\textit{baking}''. Similarly, the concept of ``\textit{writing}'' may be expressed through context-specific phrases, such as \textarabic{یک نامه بنویس}, meaning ``\textit{write a letter}''. In Indonesian, the basic-level concept of ``\textit{rice}'' is lexicalized through distinct terms depending on its processing state: ``\textit{gabah}'' (``\textit{unmilled husked rice}''), ``\textit{beras}'' (``\textit{milled uncooked rice}''), and ``\textit{nasi}'' (``\textit{cooked rice}'').

The effectiveness of this methodology was consistently demonstrated across these case studies. The average lexicalization correctness reached~95.1\% for the Arabic dialects in the kinship study and~99.8\% in the basic-level category study, while the correctness of lexical-gap identification approached~100\% in both studies following expert validation.

\subsection{Crowdsourced Results}

The crowdsourcing experiments evaluated the scalability of the proposed framework across multiple language pairs and the kinship domain. Rather than presenting each experiment in detail, this section highlights representative case studies that demonstrate the effectiveness of the proposed methodology in capturing cross-lingual lexical diversity.

The experiments focused on kinship terminology across three \textit{bilingual} language pairs---English--Persian, Arabic--Persian, and English--Turkish---as well as three \textit{monolingual} experiments mapping supra-lingual kinship concepts to the lexical inventories of Turkish, Persian, and Maba. The bidirectional design of the bilingual experiments revealed pronounced asymmetries in lexicalization between languages. For example, several English kinship concepts lacked direct lexical equivalents in Persian and therefore required descriptive expressions or semantic approximations. Conversely, Persian lexicalizes culturally specific kinship distinctions that are not expressed by single lexical items in English. Representative examples include \textit{niece}, \textit{nephew}, \textit{uncle}, \textit{aunt}, and \textit{sibling}, which constitute lexical gaps in Persian. Conversely, Persian terms such as \textarabic{عمو} (``\textit{father's brother}''), \textarabic{خاله} (``\textit{mother's sister}''), and \textarabic{عمه} (``\textit{father's sister}'') represent lexical gaps in English.

The monolingual experiments further revealed substantial lexical gaps when supra-lingual kinship concepts were mapped to Turkish, Persian, and Maba. In particular, many concepts that distinguish kinship relations according to the gender of the speaker were not lexicalized in these languages. Examples include \textit{grandfather (male speaking)}, \textit{grandfather (female speaking)}, \textit{grandmother (male speaking)}, \textit{paternal grandfather (male speaking)}, \textit{brother (male speaking)}, \textit{sister (male speaking)}, \textit{brother (female speaking)}, and \textit{sister (female speaking)}. These findings illustrate how the framework can identify fine-grained conceptual distinctions that are represented in a language-independent concept hierarchy but lack corresponding lexicalizations in individual languages.

Across the bilingual experiments, the framework identified 95~lexical gaps, 50~equivalent lexical items, and \textcolor{blue}{7~newly identified concepts}, with an average IAA of~0.92. The monolingual experiments identified 504~lexical gaps, 87~equivalent lexical items, and 4~newly identified concepts, with an average Alpha of~0.88. These results demonstrate the applicability of the proposed methodology to both bilingual and monolingual settings, enabling the systematic identification of lexical gaps, equivalent lexicalizations, and previously undocumented concepts across languages with varying patterns of lexical coverage.

Overall, the crowdsourcing experiments demonstrate that the framework is effective and scalable across bilingual and monolingual settings and across both high-resource and low-resource languages. The bidirectional methodology systematically identified lexical gaps and equivalent lexicalizations while enabling native speakers to capture language-specific semantic distinctions through structured microtasks implemented in the \textit{LingoGap} platform. In addition, the integrated \textit{quality-assurance mechanisms}---including participant filtering, IAA analysis, and expert validation---supported the reliability and consistency of the collected annotations. These findings provide empirical evidence that lexical diversity is a pervasive characteristic of natural language and show that the proposed framework offers a robust, scalable, and language-independent approach to constructing diversity-aware multilingual LSRs.

\subsection{Dataset Overview}
\label{DsOverview}

The proposed hybrid methodology resulted in the construction of multiple diversity-aware lexical datasets derived from both expert-sourcing and crowdsourcing experiments. These datasets represent one of the primary contributions of this work, providing structured multilingual resources for the systematic study of lexical diversity and cross-lingual semantic variation.



The expert-sourced datasets comprise lexical resources covering seven Arabic dialects and three Indonesian languages, as well as basic-level categories across eight languages. \Cref{tab:expert_sourcing_results} summarizes the lexical gaps and equivalent lexical items identified and collected for each language across the semantic domains investigated in the expert-sourcing experiments.

\begin{table*}[t]
\centering
\small
\begin{tabular}{llrr}
\toprule
\textbf{Experiment} & \textbf{Language} & 
\textbf{Words} & \textbf{Gaps} \\
\midrule

\multicolumn{4}{l}{\textit{\textbf{Kinship terminology}}} \\[2pt]

& Algerian Arabic    & 28 & 156 \\
& Egyptian Arabic    & 32 & 152 \\
& Moroccan Arabic    & 22 & 162 \\
& Palestinian Arabic & 23 & 161 \\
& Syrian Arabic      & 24 & 160 \\
& Tunisian Arabic    & 23 & 161 \\
& Gulf Arabic        & 28 & 156 \\
\cmidrule(lr){2-4}
& \textit{Arabic dialects subtotal} & \textbf{180} & \textbf{1,108} \\[2pt]

& Indonesian         & 11 & 173 \\
& Javanese           & 17 & 167 \\
& Banjarese          & 12 & 172 \\
\cmidrule(lr){2-4}
& \textit{Indonesian languages subtotal} & \textbf{40} & \textbf{512} \\[2pt]

\midrule
\multicolumn{4}{l}{\textit{\textbf{Basic-level categories}}} \\[2pt]

& Arabic             & 940 & 28 \\
& Turkish            & 953 & 15 \\
& Persian            & 903 & 65 \\
& Indonesian         & 948 & 20 \\
& Javanese           & 949 & 19 \\
& Banjarese          & 956 & 12 \\
& Urdu               & 955 & 13 \\
& Punjabi            & 953 & 15 \\
\cmidrule(lr){2-4}
& \textit{Basic-level subtotal}     & \textbf{7,557} & \textbf{187} \\

\bottomrule
\end{tabular}
\caption{Summary of the results obtained from the expert-sourcing experiments.}
\label{tab:expert_sourcing_results}
\end{table*}

The crowdsourcing experiments resulted in multiple diversity-aware lexical datasets in the kinship domain, constructed through both \textit{bilingual} and \textit{monolingual} experiments. The bilingual experiments covered English--Persian, Arabic--Persian, and English--Turkish, whereas the \textit{monolingual} experiments mapped supra-lingual kinship concepts to their lexicalizations in Turkish, Persian, and Maba. Across these experiments, native speakers systematically identified lexical gaps and equivalent lexicalizations, with annotation reliability assessed using Krippendorff's Alpha. \Cref{tab:crowdsourcing_results} summarizes the datasets generated in the present study. 
For completeness, you can also refer to links to the food-domain datasets generated in our previous work through bidirectional English--Arabic and Indonesian--Banjarese experiments \citep{Khalilia2025crowdsourcing}. 


\begin{table*}[t]
\centering
\caption{Summary of the results obtained from the crowdsourcing experiments.}
\label{tab:crowdsourcing_results}

\small
\setlength{\tabcolsep}{5pt}
\renewcommand{\arraystretch}{1.05}

\begin{tabularx}{\textwidth}{
    >{\raggedright\arraybackslash}X
    >{\centering\arraybackslash}p{1.45cm}
    >{\centering\arraybackslash}p{1.65cm}
    >{\centering\arraybackslash}p{1.85cm}
    >{\centering\arraybackslash}p{1.35cm}
}
\toprule
\textbf{Experiment / Direction} &
\textbf{Gaps} &
\textbf{Words} &
\textbf{New Concepts} &
\textbf{Avg. Alpha} \\
\midrule

\multicolumn{5}{l}{\textit{\textbf{Bilingual Kinship Experiment}}} \\

English $\rightarrow$ Persian
    & 9 & 8 & 0 & 1.00 \\

Persian $\rightarrow$ English
    & 27 & 3 & 3 & 0.89 \\

Arabic $\rightarrow$ Persian
    & 16 & 22 & 0 & 0.79 \\

Persian $\rightarrow$ Arabic
    & 13 & 3 & 3 & 1.00 \\

English $\rightarrow$ Turkish
    & 6 & 11 & 0 & 0.94 \\

Turkish $\rightarrow$ English
    & 24 & 3 & 1 & 0.90 \\

\midrule

\multicolumn{5}{l}{\textit{\textbf{Monolingual Kinship Experiment}}} \\

Language-independent concepts $\rightarrow$ Turkish
    & 164 & 33 & 4 & 0.88 \\

Language-independent concepts $\rightarrow$ Persian
    & 163 & 34 & 0 & 0.85 \\

Language-independent concepts $\rightarrow$ Maba
    & 177 & 20 & 0 & 0.90 \\

\bottomrule
\end{tabularx}

\vspace{2pt}

\begin{minipage}{\textwidth}
\footnotesize
\textit{Note:} ``New Concepts'' refers to newly identified concepts
in the kinship experiments. Alpha denotes the average Krippendorff's Alpha agreement value reported for the corresponding experiment or experimental groups.
\end{minipage}

\end{table*}

\Cref{tab:crowdsourced:datasets:links,tab:expert:sourced:links} present the links to the datasets\footnote{The published kinship dataset includes the collected lexical items and identified lexical gaps across the investigated languages, mapped to the original inventory of 184~kinship concepts exported from the UKC, together with newly identified concepts. Specifically, the datasets for the seven Arabic dialects and three Indonesian languages each cover 206~concepts: the original 184~UKC concepts, 19~new concepts identified in the Arabic dialect experiments, and 3~additional concepts discovered in the Indonesian language experiments. By contrast, the datasets for Turkish, Persian, and Maba, in the monolingual crowdsourcing experiments, each cover 197~kinship concepts, comprising the original 184~UKC concepts and 13~additional concepts selected from those newly identified.} generated through the crowdsourcing and expert-sourcing experiments, respectively. The crowdsourced datasets, collected using the LingoGap platform, are accessible through the LingoGap website, whereas the expert-sourced datasets are available through the Expert-sourcing Lexical Diversity website. Both resources are hosted on DataScientia\footnote{\url{https://datascientia.disi.unitn.it/}}, providing centralized access to the datasets produced using the two data collection methodologies.

DataScientia is a multidisciplinary research initiative hosted by the Department of Information Engineering and Computer Science (DISI) at the University of Trento, providing an integrated ecosystem that brings together computational linguistics, data science, artificial intelligence, and human-centered research. The initiative promotes openness, reproducibility, inclusivity, and collaboration among academia, industry, and civil society, and is organized around several complementary services, including LiveMedia for multimedia data analysis, LiveLanguage for linguistic resource development, LiveKnowledge for knowledge management and collaboration, LiveData for scalable data analysis, and LivePeople for participatory and human-centered approaches. Within the \textit{LiveLanguage} area, DataScientia hosts the LingoGap and expert-sourcing lexical diversity projects, providing access to the methodologies, experimental case studies, documentation, and tools developed for identifying lexical gaps and language-dependent concepts. In particular, the LingoGap project provides access to the requester and crowdworker interfaces used to conduct crowdsourcing experiments, together with supporting documentation and a step-by-step user manual, thereby facilitating the application and reuse of the proposed lexical-diversity methodology by researchers.

\begin{table}[t]
\centering
\caption{Links to datasets crowdsourced using LingoGap and made available through DataScientia.}
\label{tab:crowdsourced:datasets:links}

\scriptsize
\setlength{\tabcolsep}{3pt}
\renewcommand{\arraystretch}{1.0}

\begin{tabular}{
    @{}
    >{\raggedright\arraybackslash}p{4.4cm}
    >{\centering\arraybackslash}p{2.0cm}
    >{\centering\arraybackslash}p{2.0cm}
    >{\centering\arraybackslash}p{1.0cm}
    @{}
}
\toprule

\textbf{Experiment} &
\textbf{Source} &
\textbf{Target} &
\textbf{Link} \\

\midrule

English vs.\ Persian: Kinship
& English & Persian
& \href{https://ds.datascientia.eu/community/public/projects/bedff19e-40ec-42d0-9600-1cd1014cf09b}{Dataset} \\

English vs.\ Persian: Kinship
& Persian & English
& \href{https://ds.datascientia.eu/community/public/projects/34e04eb6-c776-4e54-a0e6-465a72f6031f}{Dataset} \\

Arabic vs.\ Persian: Kinship
& Arabic & Persian
& \href{https://ds.datascientia.eu/community/public/projects/65467d7d-35fa-4756-a840-83c1eb6abad6}{Dataset} \\

Arabic vs.\ Persian: Kinship
& Persian & Arabic
& \href{https://ds.datascientia.eu/community/public/projects/44cb6bef-54f0-47cd-80b5-86e25a86f4ab}{Dataset} \\

English vs.\ Turkish: Kinship
& English & Turkish
& \href{https://ds.datascientia.eu/community/public/projects/c9d0a079-56de-4878-a164-ebe75c61910f}{Dataset} \\

English vs.\ Turkish: Kinship
& Turkish & English
& \href{https://ds.datascientia.eu/community/public/projects/74f2f22a-ef58-4a8a-ae19-6aa7e55c5da0}{Dataset} \\

Kinship concepts vs.\ Turkish
& Concepts & Turkish
& \href{https://ds.datascientia.eu/community/public/projects/95718721-14dd-4c6e-a3c3-ab7a3e2cf4bc}{Dataset} \\

Kinship concepts vs.\ Persian
& Concepts & Persian
& \href{https://ds.datascientia.eu/community/public/projects/6ca5612a-1bd8-4b1d-b69e-2a4e32ce3521}{Dataset} \\

Kinship concepts vs.\ Maba
& Concepts & Maba
& \href{https://ds.datascientia.eu/community/public/projects/c0fce09e-86e0-4d28-80eb-a823097d7a37}{Dataset} \\

\bottomrule
\end{tabular}

\end{table}












\begin{table}[t]
\centering
\caption{Links to datasets collected through expert-sourcing studies and made available through DataScientia.}
\label{tab:expert:sourced:links}

\scriptsize
\setlength{\tabcolsep}{4pt}
\renewcommand{\arraystretch}{1.0}

\begin{tabular}{
    @{}
    >{\raggedright\arraybackslash}p{10.5cm}
    >{\centering\arraybackslash}p{1.1cm}
    @{}
}
\toprule

\textbf{Experiment} &
\textbf{Link} \\

\midrule

Lexical diversity in kinship across Arabic dialects
&
\href{https://ds.datascientia.eu/community/public/projects/f402520c-aaf2-40cc-9736-93a1b1ff02c8}{Dataset}
\\

Lexical diversity in kinship across Indonesian languages
&
\href{https://ds.datascientia.eu/community/public/projects/a131c694-4b75-409d-937c-f1560c2c7de5}{Dataset}
\\

Lexical diversity in the basic-level category across eight languages
&
\href{https://ds.datascientia.eu/community/ext/projects/f2970c08-c138-4913-9e85-6396e72c1859}{Dataset}

\\

\bottomrule
\end{tabular}

\end{table}

\section{Discussion}
\label{secDiscussion}

\subsection{Linguistic Insights}
\label{subsec:linguistic_insights}

The diversity-aware datasets generated through the expert-sourcing and crowdsourcing experiments provide valuable insights into how languages lexicalize concepts across diverse linguistic and cultural contexts. Collectively, the results reveal substantial variation in the extent to which concepts are shared across languages, including genetically related languages and dialects. These patterns are consistently observed across the two semantic domains investigated in this work, namely kinship and basic-level categories.

The analysis of kinship terminology across seven Arabic dialects revealed considerably greater lexical diversity than initially anticipated. In addition to the identified lexical gaps, 19~previously undocumented concepts were discovered, ten of which are lexicalized in Modern Standard Arabic (MSA), while the remaining nine are specific to individual dialects. The distribution of shared lexicalizations also varied substantially across the dialects. For example, Egyptian and Gulf Arabic exhibited the highest lexical overlap~(74.5\%), whereas Gulf and Tunisian Arabic shared only~59.5\%. More notably, the lexical overlap across all seven dialects was only~47.1\%, indicating that fewer than half of the analyzed kinship concepts were lexicalized throughout all dialects. These patterns are consistent with the historical evolution, geographical separation, and sociocultural development of individual Arabic-speaking communities.

A similarly high degree of lexical diversity was observed among Indonesian, Javanese, and Banjarese kinship terminology. Only~35.3\% of the analyzed kinship concepts were lexicalized across all three languages. Pairwise comparisons showed lexical overlaps of~60.0\% between Indonesian and Javanese, 52.9\%~between Javanese and Banjarese, and 41.2\%~between Indonesian and Banjarese. Although these languages belong to the same Malayo-Polynesian branch, they have evolved within geographically and linguistically distinct speech communities, resulting in divergent lexicalization patterns. The contrast becomes even more pronounced when the Arabic dialects and Indonesian languages are considered jointly: only 3.9\%~of the kinship concepts are lexicalized across all ten linguistic varieties, while the highest cross-group lexical overlap, observed between Egyptian Arabic and Indonesian, reaches only 5.9\%. These findings illustrate the extent to which culturally salient domains such as kinship are conceptualized and lexicalized differently across linguistic communities.

Overall, these findings demonstrate that lexical diversity is manifested not only across distantly related languages but also among dialects and genetically related languages. The consistently low lexical overlap observed in the kinship domain indicates that conceptual equivalence cannot be assumed solely on the basis of linguistic relatedness. Instead, lexical inventories are shaped by the interaction of historical contact, geographical separation, cultural practices, and sociolinguistic factors. Consequently, multilingual lexical resources and language technologies should explicitly model lexical gaps and language-specific conceptualizations rather than relying on one-to-one lexical correspondences across languages.

\subsection{Comparison: expert vs crowd}
\label{subsec:expert_vs_crowd}

The expert-sourcing and crowdsourcing methodologies proposed in this work pursue the same objective: the systematic identification of lexical gaps, equivalent lexical items, and language- or culture-specific concepts. They differ, however, in how linguistic knowledge is elicited, validated, and integrated into diversity-aware LSRs. Rather than viewing them as competing alternatives, we consider them complementary components of a unified hybrid framework. Expert-sourcing follows a \textit{top-down} strategy in which native-speaker translators and linguistic experts analyze lexical entries and validate the resulting lexical-semantic judgments. Crowdsourcing, by contrast, adopts a \textit{bottom-up} strategy that distributes these judgments among qualified native speakers through structured micro-tasks while retaining expert involvement for the validation of complex or ambiguous cases.

A principal strength of expert-sourcing is the depth of linguistic analysis it enables. Native speakers examine lexical items and lexical gaps with the support of dictionaries, typological databases, and other lexical resources. Their contributions are subsequently subjected to lexical-level validation, during which individual lexical items, lexical gaps, and proposed concepts are reviewed by a \textit{language expert}. More challenging cases, including newly identified concepts, ambiguous lexicalizations, and borderline lexical gaps, undergo an additional concept-level validation performed by a \textit{lexico-semantic expert}. This iterative validation process makes expert-sourcing particularly well suited to tasks requiring fine-grained semantic interpretation or the integration of newly identified concepts into a supra-lingual conceptual hierarchy. The expert-sourcing experiments demonstrate the effectiveness of this approach across kinship terminology, basic-level categories.

The principal limitation of expert-sourcing is its limited scalability. The methodology depends on the availability of qualified native speakers, translators, language experts, and, in some cases, lexico-semantic specialists, whose expertise may be difficult to obtain, particularly for low-resource languages. Moreover, the iterative interaction between contributors and validators makes the process time-consuming when applied to large lexical inventories. Consequently, expert-sourcing is particularly valuable when semantic precision and conceptual consistency are paramount, but becomes increasingly difficult to scale across numerous languages and large datasets.

Crowdsourcing addresses this limitation by decomposing complex lexical-semantic judgments into simple micro-tasks that can be completed by qualified native speakers rather than exclusively by linguistic experts. Contributors are required to be native speakers of the target language and to possess sufficient proficiency in the source language to interpret the lexical items under comparison. They determine whether a SL concept is lexicalized in the TL and, where appropriate, provide the corresponding lexical item. Importantly, bilingual experiments are conducted bidirectionally, from the SL to the TL and vice versa. This design enables the framework to identify lexical diversity originating from either language without privileging English or any other language as a pivot.

Replacing continuous expert supervision with distributed human annotation requires robust \textit{quality assurance} mechanisms. Accordingly, the crowdsourcing methodology incorporates quality assurance throughout the annotation process. Before annotation, contributors complete a \textit{proficiency test} and are filtered using IAA measured by Alpha. During annotation, \textit{ACQs} and \textit{completion-time} monitoring are used to identify inattentive or unreliable responses. After data collection, annotations from multiple contributors are aggregated and evaluated using Alpha, while cases satisfying the agreement threshold but remaining linguistically unresolved are referred for expert validation. Thus, crowdsourcing does not eliminate expert involvement; rather, it concentrates expert effort on cases for which collective native-speaker judgments alone are insufficient.

The experiments further demonstrate that the crowdsourcing methodology is applicable across diverse language pairs, resource conditions, and semantic domains. It was evaluated in bilingual settings involving English--Persian, Arabic--Persian, and English--Turkish kinship terminology. In addition, it was successfully applied in monolingual settings by comparing supra-lingual kinship concepts with their lexicalizations in Turkish, Persian, and Maba. This \textit{flexibility} is valuable for low-resource languages, where comprehensive lexical databases are often unavailable and lexical knowledge must instead be elicited directly from native speakers.

The two methodologies also differ in how annotation reliability is established. In expert-sourcing, reliability is achieved primarily through specialist review and iterative refinement at both the lexical and conceptual levels. In crowdsourcing, reliability emerges from the aggregation of multiple independent judgments, supported by behavioral quality assurance mechanisms and targeted expert verification. Consequently, expert-sourcing emphasizes the depth and \textit{precision} of individual linguistic analyses, whereas crowdsourcing emphasizes \textit{scalability} through the aggregation of multiple native-speaker judgments. Nevertheless, both methodologies ultimately rely on human expertise as the foundation of annotation quality.

Overall, the comparison indicates that the choice between expert-sourcing and crowdsourcing should be guided by the characteristics of the target language, semantic domain, available resources, and intended dataset size. Expert-sourcing is particularly appropriate for semantically \textit{complex or ambiguous} cases, the validation of \textit{newly} identified concepts, and tasks requiring modifications to an underlying conceptual hierarchy. Crowdsourcing, by contrast, is better suited to \textit{large-scale} lexical exploration when a sufficient pool of qualified native speakers is available, enabling broader lexical coverage while substantially reducing the amount of expert effort required for routine judgments. Their integration therefore provides an effective division of labor: crowdsourcing supports scalable lexical discovery through collective native-speaker knowledge, whereas expert-sourcing provides the specialized linguistic and conceptual expertise required for resolving difficult cases. This complementarity constitutes a key strength of the proposed hybrid framework, enabling diversity-aware LSRs to balance scalability with linguistic accuracy and semantic reliability.

\subsection{Strengths and limitations}
\label{subsec:strengths_limitations}

The proposed hybrid methodology, which integrates expert-sourcing and crowdsourcing, offers several methodological advantages for constructing diversity-aware LSRs. First, it enables the systematic identification and documentation of lexical gaps, language- and culture-specific concepts, and equivalent lexical items across languages. The \textit{direct involvement} of native speakers is particularly valuable for capturing linguistic and cultural distinctions that are often absent from existing lexical resources. Moreover, the \textit{bidirectional} design facilitates the discovery of lexical diversity from both source-to-target and target-to-source perspectives, thereby reducing the likelihood of overlooking concepts that are lexicalized in only one of the languages.

A second strength lies in the \textit{scalability and adaptability} of the crowdsourcing methodology across languages, semantic domains, and datasets of varying sizes. By decomposing complex lexical-semantic judgments into manageable microtasks, the framework enables ordinary native speakers, rather than only linguistic experts, to participate in resource construction. Data quality is maintained through multiple \textit{quality assurance mechanisms}. ACQs and completion-time monitoring help identify low-quality responses during task execution, while Krippendorff's Alpha is used to assess IAA and detect unreliable contributors during data validation. \textit{Expert review} further complements these mechanisms when linguistic judgments require specialized expertise. The LingoGap platform operationalizes this workflow through structured task management, contributor interfaces, and integrated validation procedures. Furthermore, the identified lexical gaps and lexical items can be incorporated into existing multilingual resources such as the UKC, demonstrating that the methodology supports not only the creation of new diversity-aware datasets but also the enrichment of existing LSRs.

Despite these advantages, the methodology has several limitations. Both expert-sourcing and crowdsourcing depend heavily on \textit{participant availability}. Crowdsourcing campaigns may be delayed when an insufficient number of qualified contributors is available, whereas expert-sourcing is constrained by the limited \textit{availability of linguistic experts}, particularly for low-resource languages. This dependence also limits the scalability of expert-based resource construction for large datasets. In addition, expert-sourcing frequently relies on external linguistic resources, including dictionaries, typological databases, and online lexical resources, which may themselves be incomplete, inaccurate, or outdated.

Another limitation concerns the inherent ambiguity of lexical-gap identification. Native speakers may encounter concepts that occupy a \textit{semantic gray area}, making it difficult to determine whether a source-language lexical item has a sufficiently equivalent lexicalization in the target language or should instead be classified as a lexical gap. Similar challenges arise when validating \textit{newly coined} or infrequently used lexical items that are insufficiently documented in existing resources. Moreover, the discovery of previously \textit{undocumented supra-lingual concepts} introduces additional challenges, as integrating such concepts into a concept-centered LSR may require expert review and revisions to the underlying concept hierarchy.

The methodology is also less effective at systematically capturing \textit{connotative meaning}, including emotional, cultural, metaphorical, and context-dependent aspects that extend beyond the denotative meaning of lexical items. Judgments concerning such meanings are inherently subjective and may vary according to contributors' individual experiences, regional norms, and linguistic backgrounds. Consequently, conventional IAA measures may not fully capture these sources of variation. Furthermore, the collected datasets may underrepresent intra-language sociolinguistic variation across regions, age groups, social communities, and other demographic dimensions. Crowdsourcing participants may also disproportionately represent digitally literate populations, potentially limiting the sociolinguistic representativeness of the resulting resources.

Finally, extending the methodology to \textit{broad semantic domains} presents additional resource-engineering challenges. Newly identified concepts may require modifications to existing concept hierarchies before they can be incorporated into diversity-aware LSRs. Such revisions require substantial \textit{lexico-semantic expertise} and may become increasingly time-consuming as the size and conceptual complexity of the domain grow. These limitations indicate that, although the proposed hybrid methodology provides a scalable framework for capturing lexical diversity, further research is needed to broaden participant diversity, improve the treatment of ambiguous and connotative meanings, facilitate expert validation, and streamline the integration of newly identified concepts into large-scale multilingual LSRs.


\section{Conclusion and Future Work}
\label{secConclusion}

This paper introduced a lexical-diversity-centric approach to multilingual lexical resource construction, in which lexical gaps, equivalent lexical items, and language- and culture-specific concepts are explicitly represented rather than assuming one-to-one cross-lingual equivalence. The proposed hybrid framework combines expert-sourcing and crowdsourcing to balance semantic precision with scalability while avoiding reliance on English as a pivot language.

The experimental results across the kinship and basic-level category domains demonstrate that lexical diversity is a pervasive characteristic of natural language, occurring not only between distantly related languages but also among closely related languages and dialects. For example, lexical overlap reached only 47.1\%~across seven Arabic dialects and 35.3\%~across Indonesian, Javanese, and Banjarese kinship terminology. These findings indicate that linguistic relatedness does not necessarily imply conceptual or lexical equivalence and underscore the importance of explicitly representing lexical gaps in multilingual LSRs.

The study further demonstrates the complementary roles of expert-sourcing and crowdsourcing in diversity-aware resource construction. Expert involvement is essential for resolving ambiguous cases, validating newly identified concepts, and ensuring conceptual consistency, whereas crowdsourcing enables the scalable acquisition of lexical knowledge from native speakers across diverse languages and cultures. The resulting datasets not only enrich multilingual resources such as the UKC but also provide valuable knowledge for multilingual NLP applications. Furthermore, experiments with GPT-4o, DeepSeek-V3, and Gemini 2.0 Flash reveal that current LLMs continue to face challenges in identifying lexical gaps and distinguishing genuine lexical equivalents from literal or semantically approximate translations. Likewise, the machine translation experiments highlight lexical gaps as a persistent source of semantic translation errors.

Future work will extend the proposed framework to \textit{additional languages}, \textit{dialects}, and \textit{domains}, with particular emphasis on low-resource languages and diversity-rich domains such as color and body-part terminology. Improving \textit{sociolinguistic} coverage by recruiting more diverse participant populations and developing more effective methods for capturing connotative and context-dependent meanings also remain important directions for future research.

From a methodological perspective, future versions of the LingoGap platform could incorporate real-time expert validation, \textit{gamification} mechanisms, and \textit{mobile} accessibility to broaden participation and improve the efficiency of data collection. Another promising direction is the development of semi-automated methods for \textit{integrating} newly identified concepts into large-scale concept-centered lexical resources.

Finally, diversity-aware lexical resources have the potential to support the \textit{training}, \textit{adaptation}, and \textit{evaluation} of LLMs and other multilingual NLP systems. In particular, these resources can serve as \textit{benchmark} datasets for assessing the extent to which models preserve language-specific conceptual distinctions and appropriately handle lexical untranslatability. Future research should therefore investigate their impact on cross-lingual NLP tasks, including machine translation, multilingual information retrieval, and word sense disambiguation.

\section*{Conflict of Interest Statement}
The author declares that the study was conducted in the absence of any financial or commercial relationships that could be construed as a potential conflict of interest.

\section*{Ethics Statement}

All research activities involving human participants reported in this study were performed in accordance with the \emph{Guidelines for Research Ethics in the Social Sciences and the Humanities} \citep{guidelines2022}, applicable institutional requirements, and established ethical standards for research recruiting human contributors. The study received ethical approval from the Research Ethics Committee of the University of Trento.

The \textit{ethical approval} and \textit{informed consent} procedures covered all human-participant activities reported in this manuscript, including the crowdsourcing experiments for identifying and validating lexical gaps and equivalent lexicalizations, the direct elicitation of linguistic data from Maba native speakers, and the LingoGap UX/UI survey.

Prior to participation, all contributors were informed about the \textit{scope} and \textit{purpose} of the research, the procedures involved, the intended use of the collected data, and their rights as research participants. Participation was voluntary, and \textit{consent} was obtained from all contributors \textit{before} their involvement in the respective experiments or survey. Contributors were also informed of their right to \textit{withdraw} from the study without penalty.

Participant \textit{privacy} and \textit{confidentiality} were protected throughout the research process. Participant identities were \textit{anonymized} during data collection, analysis, and reporting, and no personally identifiable information is disclosed in the manuscript or in the publicly released datasets.




\section*{Author Contributions}
HK conceptualized and supervised the study, conducted the experiments, validated the collected lexical-diversity data, and wrote the original manuscript draft. The experimental results and collected data were further validated in collaboration with colleagues acknowledged in the Acknowledgments section. HK and another colleague, who is also acknowledged in the Acknowledgments section, validated the newly identified concepts. HK reviewed and revised the manuscript and approved the final version for submission. HK is the sole author of this manuscript.

\section*{Funding}
The author declares that financial support was received for the publication of this research. It is funded by the European Union, Grant Agreement No. 101214000 — TRUMAN — HORIZON-CL4-2024-HUMAN-03.

\section*{Acknowledgments}
We would like to thank University of Trento and Palestine Technical University(PTUK)--Kadoorie for their support. We are also grateful to our colleagues in the KnowDive Research Group at the University of Trento and to our collaborators at partner institutions for their valuable contributions to this research.

We are particularly grateful to Prof. Fausto Giunchiglia, Head of the KnowDive Research Group at the University of Trento, for his overall supervision and support with funding acquisition. We thank Prof. G\'abor Bella of IMT Atlantique, Lab-STICC UMR CNRS 6285, Brest, France, for his contributions to the conceptualization and formal analysis of the research, as well as for validating the newly identified concepts and supporting their integration into the UKC. We also thank Prof. Jahna Otterbacher of CYENS--Centre of Excellence and the Open University of Cyprus, Nicosia, Cyprus, for her contributions to the formal analysis and for reviewing the manuscript, particularly the crowdsourcing component.

We are grateful to Prof. Rusma Noortyani of Lambung Mangkurat University, Indonesia, and Mr. Shandy Darma of the University of Trento, Italy, for their assistance in participant recruitment, experiment administration, and validation of the Indonesian experiments. We also thank Ms. Kübra Korkmaz of the University of Trento, Italy, for her assistance in participant recruitment, experiment administration, and validation of the Turkish experiments.

\textcolor{blue}{We extend our thanks to Mr. Ali Hamza of the University of Trento, and Ms. Sehrish Habib of Lahore University of Management Sciences (LUMS), Pakistan, for their contributions to conducting the Urdu and Punjabi experiments}. Finally, we thank Mr. Arya Torabi of Sharif University of Technology (SUT), Tehran, Iran, for his assistance in recruiting participants and validating the Persian experiments.


\section*{Transparency Statement}

The author confirms that this manuscript provides a transparent and accurate account of the research reported. This work is related to the previously published study, ``\textit{Crowdsourcing Lexical Diversity}'' \citep{Khalilia2025crowdsourcing}, which focused on the development and evaluation of a crowdsourcing methodology for identifying cross-lingual lexical gaps and equivalent lexicalizations, primarily through experiments on \textit{food} terminology. The present study has a broader scope and introduces a hybrid framework that integrates \textit{expert-sourcing} and \textit{crowdsourcing} for developing diversity-aware multilingual LSRs. It extends the previous work through additional \textit{bilingual} and \textit{monolingual} experiments across multiple languages and semantic domains, particularly \textit{kinship} and \textit{basic-level categories}. The crowdsourcing component of the present study builds upon the methodology introduced in \citet{Khalilia2025crowdsourcing}, while the overall framework, additional experiments, and integrated analysis presented here extend beyond the scope of the earlier work.

\section*{Data Availability Statement}
The diversity-aware datasets analyzed and generated in this research are publicly available through the links provided in \Cref{tab:crowdsourced:datasets:links,tab:expert:sourced:links}.




\bibliographystyle{apalike}
\bibliography{main}

\end{document}